\documentclass[pdflatex,sn-vancouver-num]{sn-jnl}
\usepackage[T1]{fontenc}
\usepackage[utf8]{inputenc}
\usepackage{microtype}
\usepackage{amsmath,amssymb}
\usepackage{graphicx}
\usepackage{booktabs}
\usepackage{array}
\usepackage{multirow}
\usepackage[section]{placeins}
\usepackage{xurl}
\graphicspath{{figures/}}
\hypersetup{
    pdftitle={Evaluating ImageNet Xception and Radial Fourier Features alongside Frozen CLIP for Deepfake Detection},
    pdfauthor={Ashish Pandey, Sandesh Kuikel, Shreya Upreti, Subash Kandel, Subarna Shakya},
    pdfkeywords={deepfake detection, frozen features, feature fusion, frequency analysis, cross-dataset evaluation},
    colorlinks=true,linkcolor=blue,citecolor=blue,urlcolor=blue
}
\newcommand{\mdfftablesetup}{%
  \tablebodyfont
  \setlength{\tabcolsep}{4pt}%
  \renewcommand{\arraystretch}{1.18}%
}
\begin{document}

\title[Frozen feature fusion for deepfake detection]{Evaluating ImageNet Xception and Radial Fourier Features alongside Frozen CLIP for Deepfake Detection}
\author*[1]{\fnm{Ashish} \sur{Pandey}}
\author[1]{\fnm{Sandesh} \sur{Kuikel}}
\author[1]{\fnm{Shreya} \sur{Upreti}}
\author[1]{\fnm{Subash} \sur{Kandel}}
\author[1]{\fnm{Subarna} \sur{Shakya}}
\affil[1]{\orgdiv{Department of Electronics and Computer Engineering},
\orgname{Institute of Engineering, Pulchowk Campus, Tribhuvan University},
\orgaddress{\city{Lalitpur}, \country{Nepal}}}

\abstract{Frozen pretrained features support deepfake detection, but evaluating additional descriptors requires separating their contribution from changes in the classifier. We examine ImageNet Xception features and radial Fourier power spectra alongside frozen Contrastive Language-Image Pre-training (CLIP) features. Multi-Domain Feature Fusion (MDFF) trains a classification head over cached descriptors, including CLIP ViT-B/32 features. Comparisons with single-descriptor and concatenation baselines use 191,876 frames from the FaceForensics++ group, Celeb-DF, Deepfake Detection Challenge and Human-Indistinguishable Deepfake datasets, with one split by video or still image and three training seeds. Input-suppression diagnostics use one seed; leave-one-dataset-out tests use three seeds to examine transfer. Macro area under the receiver operating characteristic curve (AUC), averaged equally across dataset groups, is $0.882\pm0.006$ for MDFF and $0.876\pm0.001$ for CLIP-only; $\pm$ denotes population seed standard deviation. The ordering reverses in one seed; MDFF has lower frame-weighted accuracy and pooled F1. On seed 42, supplying only CLIP features to the larger MDFF head yields macro AUC $0.018$ above the dedicated CLIP-only head. CLIP-containing configurations score lower in macro AUC with Xception supplied and higher with the radial spectrum. Mean excluded-dataset AUC is $0.669$ for MDFF and $0.659$ for CLIP-only. The small full-model margin does not establish a benefit from adding descriptors. The findings remain exploratory because some final test videos had already informed preliminary tuning, sampling was selected after test inspection, and input conditions differed in dropout exposure.
}
\maketitle

\section{Introduction}
\label{sec:introduction}

Deepfakes are synthetic or manipulated media in which a person's appearance,
identity, or speech is altered using generative models. These models can produce
realistic facial images and alter faces in existing
videos~\citep{chesney2019deepfakes,goodfellow2014generative,rombach2022ldm,tolosana2020deepfakes}.
When presented as authentic, manipulated facial content can be used for political
disinformation, non-consensual intimate imagery, and impersonation fraud, and can
erode trust in visual evidence~\citep{chesney2019deepfakes,henry2020image,mirsky2021creation}.
Automated deepfake detection seeks to distinguish such content from authentic
imagery. A detection model may encounter media whose source generator, compression
history, and capture conditions are unknown. Evaluating a detection model on
datasets excluded from training helps assess whether its performance transfers
to unfamiliar data.

Published evaluations show that performance within one dataset can differ from
performance on another. \citet{li2020celeb} evaluated published Xception detectors trained
on FaceForensics++ and reported lower performance on Celeb-DF than on the DeepFake
subset of FaceForensics++. DeepfakeBench also documents how
differences in preprocessing and evaluation settings complicate comparisons
between detectors~\citep{yan2023deepfakebench}. These findings motivate evaluating
transfer separately from performance on familiar dataset sources, with the
experimental setup stated explicitly.

Frozen representations allow detector comparisons while keeping the pretrained
encoders fixed. A detection head is the trainable network that maps the feature
vectors to a classification score. \citet{ojha2023universal} showed with UniFD that image representations from
Contrastive Language-Image Pre-training (CLIP) support synthetic-image detection using simple
classifiers. CLIP's encoder is pretrained on image-text
pairs~\citep{radford2021clip}. Its usefulness for detection raises a practical
question: what do additional feature sources contribute? Wavelet-CLIP combines
wavelet analysis with CLIP features for face forgery detection, while FatFormer
adapts image and frequency features within a pretrained vision-language
model~\citep{baru2024waveletclip,liu2023fatformer}. GenD by \citet{yermakov2025gend} instead
updates an encoder's layer-normalisation parameters. These approaches motivate
examining feature fusion separately from encoder adaptation.

We examine the addition of frozen spatial and frequency descriptors to frozen
CLIP features. Within each experiment, configurations use the same face
crops, so adding a descriptor changes the representation without increasing the training data. The
spatial descriptor comes from ImageNet-pretrained Xception, and the frequency
descriptor is a radial power spectrum computed using the fast Fourier transform
(FFT). The CLIP descriptor is extracted from the ViT-B/32 vision transformer
(ViT) before its final projection into CLIP's shared image-text embedding space.
Multi-Domain Feature Fusion (MDFF) trains refinement,
projection, fusion, and classification layers over these cached descriptors.
We compare MDFF with classifiers trained on each descriptor alone and with
a concatenation baseline. We also retrain MDFF with selected inputs set to zero
while retaining its architecture.

The experiments use the FaceForensics++ (FF++) group, Celeb-DF, Deepfake Detection
Challenge (DFDC), and Human-Indistinguishable Deepfake (HiDF) datasets. Pooled
testing holds out source items from dataset groups present during training.
A source item is one video or one HiDF still image; its frames remain in the same
partition. The main comparisons use one fixed split and three training seeds.
Leave-one-dataset-out (LOO) testing excludes one entire dataset from each
training and validation fold. Here, cross-dataset transfer refers to performance
on that excluded dataset; temporal drift is not evaluated. Input-suppression
and component diagnostics use one seed. Earlier model development reused videos
from these dataset groups (Section~\ref{subsec:validity_limits}).

The dataset groups differ in size and class prevalence, so a detector ranking
may depend on whether scores average groups equally or weight them by frame
count, and on whether ranking or thresholded performance is measured. We examine
these choices alongside descriptor comparisons through three research questions:
\begin{itemize}
    \item RQ1: How does fusion of the frozen descriptors compare with single-descriptor and
    concatenation baselines on pooled test samples, and how do metric
    aggregation and class prevalence affect the interpretation?
    \item RQ2: How does withholding feature inputs or changing fusion-head
    components affect MDFF in the single-seed diagnostics?
    \item RQ3: How do MDFF and the CLIP-only head compare when the test dataset
    is excluded from training and checkpoint selection, and how do their
    pooled-to-excluded differences compare?
\end{itemize}

The primary metric is macro area under the receiver operating characteristic
curve (AUC), the unweighted mean across dataset groups. The CLIP-only detector is
the strongest single-descriptor baseline by mean macro AUC, while the small full-model margin
depends on seed, metric and dataset. Input suppression identifies combinations
for further testing but does not isolate descriptor effects from dropout and
checkpoint selection. MDFF and CLIP-only both score lower on average in
excluded-dataset testing than in pooled testing under different training and
test compositions.

\section{Related work}
\label{sec:related_work}

\subsection{Cross-dataset deepfake detection}

Cross-dataset evaluation tests whether a detector transfers beyond the conditions
represented in its training data. FaceForensics++, Celeb-DF, and DFDC differ in
how their videos were collected and manipulated, and their evaluations show that
performance on one source need not predict performance on
another~\citep{rossler2019faceforensics,li2020celeb,dolhansky2020dfdc}.
\citet{geirhos2020shortcut} describe shortcut learning as reliance on decision rules that work
under standard benchmark conditions but fail when those conditions
change. In deepfake detection, GenD examines this issue
through paired real/fake training videos, reporting better transfer with
same-source pairs than with unpaired examples~\citep{yermakov2025gend}.
A cross-dataset performance gap motivates examining such dependencies, although
the gap alone does not identify which cues a detector used.

Benchmark design also affects what can be concluded about transfer. DeepfakeBench
standardises data processing and detector evaluation, while DF40 expands coverage
of manipulation and synthesis methods~\citep{yan2023deepfakebench,yan2024df40}.
Deepfake-Eval-2024 evaluates content circulated online and reports substantial
degradation relative to academic benchmarks~\citep{chandra2025deepfakeeval}.
These studies distinguish performance on familiar benchmark sources from
performance under broader acquisition and generation conditions. \citet{layton2024unbalanced}
also identify class imbalance and limited metric reporting as obstacles to
comparing deepfake detectors. These concerns motivate
reporting group-balanced and pooled summaries alongside class-specific metrics.
We report both pooled and LOO results to distinguish comparisons on familiar
dataset sources from transfer to an excluded dataset.

\subsection{Spatial detectors}

Convolutional neural network (CNN) detectors learn spatial evidence of
manipulation. MesoNet uses a compact face-forgery architecture, and Xception was
evaluated as a reference detector on
FaceForensics++~\citep{afchar2018mesonet,rossler2019faceforensics,chollet2017xception}.
Later work explicitly targets transfer across manipulation methods. Face X-ray
learns a representation of blending boundaries using synthetically blended
training images~\citep{li2020facexray}. \citet{shiohara2022sbi} generate self-blended
images (SBIs) from individual pristine images to train detectors on common
blending artifacts. Both approaches tie the training signal
to how facial composites are formed. The spatial branch in MDFF instead uses
ImageNet-pretrained Xception without updating its encoder on manipulation
labels. 

\subsection{Frequency-domain detectors}

Frequency analysis can expose spectral differences associated with image
synthesis~\citep{durall2019unmasking,frank2020leveraging}. For face forgery,
F3-Net uses the discrete cosine transform (DCT) to construct decomposed image
components and local frequency statistics in a two-stream learned
model~\citep{qian2020f3net}. \citet{luo2021highfrequency} combine red-green-blue (RGB) image features with multi-scale
high-frequency features through residual-guided spatial attention and
cross-modality attention. Spatial-Phase Shallow Learning (SPSL)
combines spatial images with Fourier phase information in a shallow
Xception~\citep{liu2021spsl}. These methods train spatial and frequency features
jointly, using inputs that retain local structure or phase information.

FreqNet and high-frequency enhancement networks further investigate learned
frequency cues~\citep{tan2024freqnet,gao2024hfe}. Such cues depend on image
formation and processing: \citet{chandrasegaran2021closer} show that Fourier-spectrum
discrepancies can arise from generator design rather than being inherent to
synthetic imagery. MDFF uses a fixed
128-dimensional radial FFT power profile, which discards phase and angular
variation. Its frequency comparisons concern this descriptor and do not test
the learned frequency representations used in F3-Net, Luo et al., or SPSL.

\subsection{Semantic and vision-language features}

Identity provides one form of high-level evidence for face forgery detection.
The Identity Consistency Transformer (ICT) detects identity inconsistencies
between inner and outer facial regions for celebrity protection~\citep{dong2022ict}.
Broader visual representations can be obtained through image-text pretraining,
as in CLIP~\citep{radford2021clip}.

UniFD shows that frozen CLIP features with a linear classifier or a
nearest-neighbour rule can support detection of previously unseen
generators~\citep{ojha2023universal}. \citet{cozzolino2024raising} train a linear support vector
machine on frozen CLIP features from paired real and generated images, reporting
transfer across generators and robustness to post-processing with limited
training examples. RINE learns to combine intermediate
CLIP representations, while ForgeLens guides and integrates features from stages
of a frozen CLIP-ViT encoder~\citep{koutlis2024rine,chen2024clip}.
Self-supervised encoders such as DINOv2 provide another source of
representations, whose adaptation to detection has also been
examined~\citep{oquab2023dinov2,nguyen2024dino}.

Recent methods differ in where detection training changes the pretrained model.
RepDFD learns visual input perturbations and constructs face-informed text prompts
while keeping CLIP's internal weights frozen~\citep{lin2025repdfd}. Its image
representations change as the input perturbations are learned, so frozen weights
can still support adaptation during extraction. Forensics Adapter freezes CLIP
and learns a blending-boundary adapter that
interacts with intermediate features and token processing for local facial
forgery detection~\citep{cui2025forensicsadapter}. Effort preserves principal
components of a pretrained vision encoder while adapting a complementary
subspace for AI-generated-image detection, including natural images and
faces~\citep{yan2025effort}. GenD updates layer-normalisation parameters and
studies the role of paired training data~\citep{yermakov2025gend}. These approaches
make encoder adaptation and training-data construction relevant alternatives to
adding separately extracted descriptors.

\subsection{Fusion-based detectors}

Fusion can combine evidence across domains, encoder layers, or time. Wavelet-CLIP
applies a wavelet transform to frozen CLIP feature vectors within a trained
classification head for face forgery detection, while
FatFormer uses image and frequency adapters with language-guided learning for
synthetic-image detection~\citep{baru2024waveletclip,liu2023fatformer}.
AIDE combines ConvNeXt-based OpenCLIP features with noise features from image
patches selected by high and low DCT scores~\citep{yan2025sanity}. Its frequency
selection preserves local patch evidence; MDFF summarises the whole face crop
with a global radial power profile.

Temporal approaches use relationships between frames: CAST applies
cross-attentive spatio-temporal fusion, and AltFreezing alternately freezes
spatial and temporal weight groups during training~\citep{thakre2025cast,wang2023altfreezing}.
MDFF follows the frozen-feature approach using CLIP ViT-B/32 and tests the
addition of cached ImageNet Xception features and radial Fourier power spectra.
It trains downstream layers over fixed vectors, without encoder adaptation or
temporal modelling. The experiments compare feature configurations within this
protocol; they do not rank MDFF against published scores of these methods.
Appendix~\ref{app:related_work} summarises their design and evaluation choices.

\section{Methodology}
\label{sec:methodology}

MDFF combines frozen spatial, frequency, and CLIP descriptors in a trainable head
for frame-level deepfake detection. The descriptors are cached before head
training, so the feature sources remain unchanged during the comparisons.

\subsection{Task and problem formulation}

Each input is a detected face crop $\mathbf{x}$ with label $y\in\{0,1\}$, where
$0$ denotes real and $1$ denotes fake. The detector classifies individual crops;
it does not aggregate predictions across a video or model temporal relationships.
Three fixed feature functions map the same crop to spatial, frequency, and
CLIP descriptors, with subscripts $s$, $q$, and $c$, respectively:
\begin{equation}
\mathbf{f}_s=\phi_s(\mathbf{x}),\quad
\mathbf{f}_q=\phi_q(\mathbf{x}),\quad
\mathbf{f}_c=\phi_c(\mathbf{x}).
\label{eq:feature_functions}
\end{equation}
The trainable function $g_{\theta}(\mathbf{f}_s,\mathbf{f}_q,\mathbf{f}_c)$ maps
these descriptors to a logit $z\in\mathbb{R}$, with detection probability
$\hat{p}=\sigma(z)$. Here $\sigma$ is the sigmoid function, and $\theta$ contains
the parameters of the refinement, projection, fusion, and classification layers,
including the attention temperature. The feature functions are not optimised on
the detection labels. Training fits $\theta$ using labelled training crops and
the objective in Section~\ref{subsec:training}.

Single-descriptor and concatenation baselines compare complete detectors with
different trainable heads. Input suppression trains a newly initialised MDFF head
for each condition while retaining all branches and the fusion operation
(Section~\ref{subsec:diagnostic_protocol}). Pooled and excluded-dataset evaluation
is defined in Section~\ref{subsec:split_design}.

\subsection{Frozen representations}
\label{subsec:feature_extraction}

Global average pooling of frozen ImageNet-pretrained Xception features gives
the spatial descriptor, $\mathbf{f}_s\in\mathbb{R}^{2048}$. The frequency
descriptor, $\mathbf{f}_q\in\mathbb{R}^{128}$, is a log-compressed radial power
profile computed from the face crop. The CLIP descriptor,
$\mathbf{f}_c\in\mathbb{R}^{768}$, is the pre-projection output of the frozen
CLIP ViT-B/32 image encoder.

Descriptors are normalised using training-split statistics
(Section~\ref{subsec:feature_normalisation}). Section~\ref{subsec:input_configuration}
summarises image preprocessing and radial-profile construction; their full
implementation is given in Appendix~\ref{app:implementation}.

\subsection{Fusion and prediction}
\label{subsec:fusion}

\begin{figure}[!htbp]
    \centering
    \includegraphics[width=\textwidth]{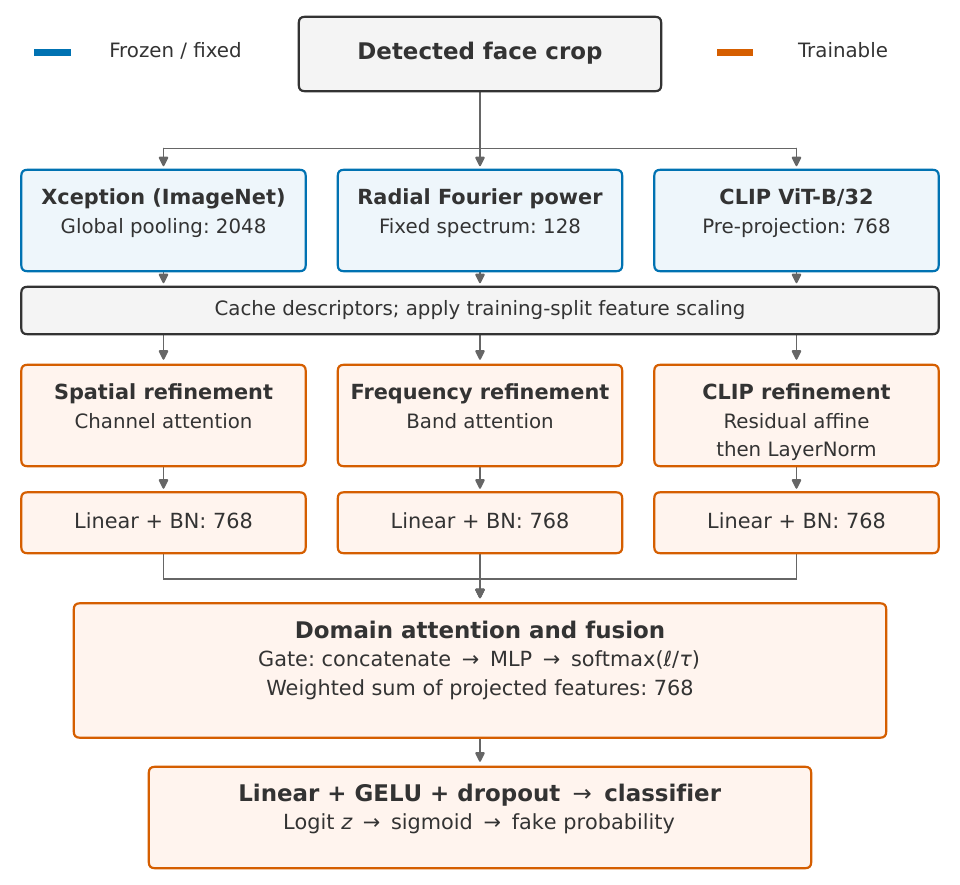}
    \caption{MDFF architecture. Frozen ImageNet Xception features, radial Fourier
    power profiles, and frozen pre-projection CLIP ViT-B/32 features have
    dimensions 2048, 128, and 768, respectively. Blue boxes denote the fixed
    feature sources; orange boxes denote the trainable head. Cached descriptors
    use training-split feature scaling. BN denotes batch normalisation. A sigmoid
    maps the final logit to a
    fake-class probability}
    \label{fig:architecture}
\end{figure}

Spatial channels and frequency bands are reweighted by separate
squeeze-and-excitation (SE) modules. CLIP refinement applies attention to a single
feature vector, reducing to a residual affine map followed by layer normalisation.
Each refined descriptor is projected into a common 768-dimensional space. Let $\hat{\mathbf{f}}_i$ denote the projected
vector for branch $i\in\{s,q,c\}$. A multilayer perceptron (MLP) uses the three
projected vectors to predict one weight logit per branch for each sample. A softmax with a
learned temperature produces the weights $\alpha_i$, and the fused vector is
\begin{equation}
\mathbf{h}
=
\sum_{i\in\{s,q,c\}}\alpha_i\hat{\mathbf{f}}_i.
\label{eq:fusion}
\end{equation}
A linear layer with a Gaussian error linear unit (GELU) activation and dropout
processes $\mathbf{h}$ before classification. The classifier maps $768\rightarrow384\rightarrow192\rightarrow1$ using batch
normalisation (BN), GELU activations, and dropout. It returns a raw
logit $z$. Figure~\ref{fig:architecture} shows the frozen feature sources and
the trainable head. The layer equations, dimensions, and attention implementation
are given in Appendix~\ref{app:fusion_implementation}.

\section{Experimental protocol}
\label{sec:experimental_protocol}

\subsection{Data and preprocessing}
\label{subsec:data_preprocessing}

\subsubsection{Dataset composition}

The corpus contains 191,876 frames from four dataset groups
(Table~\ref{tab:source_counts}). The FF++ group combines c23 high-quality
compressed videos with DeepFakeDetection (DFD) fakes but no DFD originals,
creating a class-source imbalance. Celeb-DF uses
only the 518 videos of its official test list; the remaining 6,011 videos are
unused. This subset is internally resplit, so its results do not follow the
official Celeb-DF test protocol. DFDC uses training partitions 0, 10, 26, 30 and
49; 951 loaded items yield no complete feature set, and logs do not distinguish
decoding from face-detection failures. HiDF contributes still images and videos
and is the largest group. Only samples with all three descriptors are retained.

Different retention rates, modality mixtures and class prevalence limit interpreting
the score ordering as dataset difficulty. Appendix~\ref{app:dataset} gives the
detailed source inventories, exclusions and HiDF file/identifier reconciliation.

\begin{table}[!htbp]
\mdfftablesetup
\caption{Dataset composition after complete three-descriptor extraction}
\label{tab:source_counts}
\label{tab:retained_yield_label}
\label{tab:dataset_balance}
\label{tab:preprocess_manifest}
\centering
\setlength{\tabcolsep}{1.5pt}
\begin{tabular}{@{}>{\raggedright\arraybackslash}p{0.18\linewidth}>{\centering\arraybackslash}p{0.115\linewidth}>{\centering\arraybackslash}p{0.115\linewidth}>{\centering\arraybackslash}p{0.13\linewidth}>{\centering\arraybackslash}p{0.11\linewidth}>{\centering\arraybackslash}p{0.11\linewidth}>{\centering\arraybackslash}p{0.12\linewidth}@{}}
\toprule
\textbf{Dataset group} & \textbf{Items loaded} & \textbf{Items kept} & \textbf{Frames}
& \textbf{Real yield} & \textbf{Fake yield} & \textbf{Fake:real} \\
\midrule
FF++ group & 7,000 & 6,994 & 33,832 & 4.97 & 4.81 & 5.8:1 \\
Celeb-DF & 518 & 518 & 2,558 & 4.89 & 4.96 & 1.9:1 \\
DFDC & 12,329 & 11,378 & 42,342 & 3.88 & 3.69 & 5.3:1 \\
HiDF & 78,553 & 78,508 & 113,144 & 1.40 & 1.49 & 0.88:1 \\
\midrule
\textbf{Total} & -- & \textbf{97,398} & \textbf{191,876} & -- & -- & 1.64:1 \\
\bottomrule
\end{tabular}
\par\vspace{1mm}
{\tablefootnotefont\raggedright Items kept contribute at least one frame with all three features.
The HiDF loaded count includes 42 additional real-image file entries that share
IDs with other files; they do not represent additional unique source IDs.
Real and fake yields are frames per kept source item of each label; they are not
pre-retention failure rates. HiDF includes still-image and video items.
Fake:real denotes the frame-count ratio. Celeb-DF uses its test-list subset;
DFDC uses only the loaded partitions. Dashes indicate summaries not reported.
\par}
\end{table}

\subsubsection{Face crops and feature extraction}
\label{subsec:preprocessing}
\label{subsec:input_configuration}

Each video contributes up to five uniformly sampled frames. The highest-confidence
face detection is expanded by 15\% of its longer side on each side and resized
to $299\times299$;
non-square crops change aspect ratio. HiDF still images follow the same crop
path without temporal sampling. Xception and CLIP use their pretrained input
transformations. The frequency descriptor uses grayscale conversion, a periodic
Hann window, radial averaging of Fourier power, log compression and interpolation
to 128 values. Appendix~\ref{app:implementation} specifies the detector, crop
rounding, decoder fallbacks, input transformations and feature calculations.

\subsection{Evaluation design and metrics}
\label{subsec:evaluation_design}

\subsubsection{Pooled and excluded-dataset splits}
\label{subsec:split_design}

The manifest is split at video/source-item level into 70\% training, 10\%
validation, and 20\% test partitions with stratification by dataset and label,
using split seed 42. Frames from the same video or source item do not cross split
boundaries. The resulting split sizes are 134,297 training frames, 19,196
validation frames, and 38,383 test frames. The training set contains 50,918 real
frames and 83,379 fake frames, a fake-to-real ratio of 1.64:1. 

Grouping each video's frames in one partition reduces leakage between frames
from the same item, but does not ensure identity or source independence between
partitions. For the FF++ group, the split is applied to video/source-item
identifiers rather than to the original FF++ source-video identity or source-target
pair, so related originals and manipulations can appear in different partitions. For
DFDC, actor identities are not available in the split manifest, so the
same actor may appear in both training and test videos. The manifests also do not
verify pixel-level duplication across different identifiers or rule out identity,
actor, or source-content overlap.

HiDF also requires checking source content beyond distinct item identifiers.
Its documentation defines image IDs with a letter and five digits: the prefixes
\texttt{c} and \texttt{f} denote CelebA-HQ and Flickr-Faces-HQ (FFHQ), and a fake
image's filename identifies its base and target source images~\citep{hidf2025documentation}.
A literal filename-token audit finds matches to training items for 14,163 of
15,701 test items (90.2\%). This all-item percentage includes video names, whose
base-video ID format is not defined by the image-ID convention. A separate
still-image check confirms shared source-image IDs across training and test
labels (Appendix~\ref{app:dataset}). These source links limit interpreting the
pooled split as independent in image content; the audit does not establish
pixel-level duplication, person identities or the effect on measured AUC.

Here, final fitting denotes head training and validation-based checkpoint
selection. LOO experiments use uniform sampling (without WRS). For each excluded dataset, all frames
from that dataset form the test set, while the remaining three datasets are split
87.5/12.5 into training and validation partitions at video/source-item level with
stratification by dataset and label. Z-score statistics are recomputed from each
LOO training split only. The folds inherit settings from preliminary multi-dataset
experiments (Section~\ref{subsec:training}); that earlier development was not
isolated from the eventual excluded datasets.
Section~\ref{subsec:validity_limits} discusses the implications of this inherited
development history.

\subsubsection{Metrics and uncertainty}
\label{subsec:metrics_uncertainty}

The primary metric is macro AUC, the unweighted mean of per-dataset-group AUCs
across the FF++ group, Celeb-DF, DFDC, and HiDF. Each group contributes
equally despite differences in frame count. Frame-weighted AUC averages the same
group AUCs using frame counts; pooled AUC instead ranks all test-frame scores
together. These are different summaries, as examined in
Section~\ref{subsec:pooled_comparisons}.

Accuracy, balanced accuracy, precision, recall, and F1 at threshold $0.5$ are
secondary metrics. Fake is the positive class for precision, recall, and F1.
Dataset-mean F1 averages the four groups' fake-class F1 scores; it does not
average over the real and fake classes. Balanced accuracy gives those two class
recalls equal weight and is useful for the fake-majority FF++ and DFDC groups.
Average precision (AP) is available only from the saved seed-42 MDFF
precision--recall figures for the two sampling schemes; these supporting results
are reported in Appendix~\ref{app:wrs_metrics}.

Main pooled comparisons use training seeds 42, 123, and 456 on one fixed split.
Unless otherwise stated, $\pm$ values are population standard deviations over
these three runs, not confidence intervals. We report seed ranges alongside the
means, and calculate averages and differences before rounding the underlying metrics. The
seed summaries describe variation from training on this split; they do not
estimate uncertainty from test-set sampling or the choice of split.
Appendix~\ref{app:wrs_metrics} reports the detailed seed and partition comparisons.

Appendix~\ref{app:dataset} gives class-specific test-frame and source-item counts. Celeb-DF contains only 104 test videos, including 36 real videos, while
receiving the same macro-AUC weight as each larger group. Multiple frames from
one source can be correlated, so uncertainty in frame-level AUC must account
for clustering~\citep{obuchowski1997clustered}. Comparing detectors on the same
test frames additionally requires the covariance of their AUC
estimates~\citep{hanley1983paired,delong1988correlated}. Per-sample scores were not saved and were not
regenerated for this study. We therefore do not report cluster-aware test-sampling intervals or
a paired confidence interval for the MDFF-CLIP difference. The seed variation and test
support constrain interpretation of the small observed difference without
establishing equivalence between the detectors.

\subsection{Training and comparison procedures}
\label{subsec:training_comparisons}

\subsubsection{Feature scaling and optimisation}
\label{subsec:feature_normalisation}
\label{subsec:training}

Descriptors are z-scored using training-only statistics, recomputed for each LOO
training pool. Heads use a class-weighted focal objective ($\gamma=2$) with label smoothing
($\epsilon=0.05$). Feature-level Mixup uses a $\mathrm{Beta}(0.3,0.3)$ coefficient
with batch probability $0.5$. AdamW uses a peak learning rate of $3\times10^{-4}$
and weight decay $10^{-4}$, with five warmup epochs followed by cosine decay.
Training uses batches of 128 for at most 50 epochs. The positive-class
weight down-weights the majority fake-class term; it is unchanged under weighted
random sampling (WRS)
and recalculated for each LOO training pool. MDFF additionally uses batch-shared
domain dropout with masking probability $0.15$ on refined descriptors, retaining
at least one supplied descriptor.

Checkpoints maximise pooled validation F1 with fake as the positive class and
threshold $0.5$; a separate patience rule controls early stopping. HiDF supplies
58.6\% of validation frames, whereas the primary macro AUC weights the four
dataset groups equally. Thus checkpoint selection and the primary evaluation
metric weight the data differently.

Settings were chosen manually on an earlier corpus with an 80/20 video-level
split, without a systematic search or surviving individual trial records. They
were fixed before the final split and not retuned on its validation or test
results. The corpora largely share videos, so some final test videos had already
informed development. Appendix~\ref{app:implementation} gives the loss,
augmentation equations, full hyperparameters and stopping rules.

\subsubsection{Sampling and model comparisons}
\label{subsec:diagnostic_protocol}

Uniform shuffled sampling is compared with WRS using inverse-dataset-frequency
weights. WRS balances dataset frequency rather than classes within a group.
Uniform sampling was selected for the main presentation after test inspection;
validation favours the same choice but does not undo this selection history.
The per-seed evidence is retained in Appendix~\ref{app:implementation}.

Single-descriptor and concatenation baselines use different heads from MDFF.
They share its objective, Mixup, optimiser/schedule, selection rules and three
training seeds; branch refinement and domain dropout apply only to MDFF.
Labels S, F and C denote supplied spatial, frequency and CLIP descriptors;
F corresponds to subscript $q$ in the equations. Each suppression run starts
from a newly initialised MDFF head, using seed 42 and the fixed data split.
Selected normalised input vectors are zeroed before refinement, while all
branches, attention logits and the three-way softmax remain present. Biases and
affine normalisation may still produce non-zero downstream vectors. These are
input-suppression conditions, not architectures with branches removed.

Dropout exposure also differs: C never masks its supplied CLIP descriptor,
whereas FC and SFC can mask CLIP while another descriptor remains. Component
variants are likewise single-seed diagnostics: the SE variant bypasses spatial
SE and frequency band attention together; the binary cross-entropy (BCE) variant
removes focal modulation and smoothing together but retains class weighting;
an identity map bypasses CLIP refinement
while retaining its parameters. Full head specifications and training details are in
Appendix~\ref{app:implementation}.

\subsection{Implementation and reproducibility}
\label{subsec:implementation_reproducibility}

Training uses cached vectors from frozen encoders. MDFF has 7,008,917 trainable
parameters, compared with 370,945 for the dedicated CLIP-only head. Of MDFF's
parameters, 1,181,184 query/key parameters do not affect its single-token CLIP
refinement, leaving 5,827,733 on the effective output path. The resulting
comparison does not isolate feature content from head design. The refinement
equations are given in Appendix~\ref{app:fusion_implementation}.

The planned release includes preprocessing/training code, manifests, feature
statistics, aggregate metrics, plotting records and 67 archived checkpoints,
subject to redistribution terms. Per-sample prediction scores were not retained
and were not regenerated. Appendix~\ref{app:implementation} records the available
software/resource information and qualified head-only timings.

\section{Results and discussion}
\label{sec:results}

The main comparisons use uniform sampling, chosen after test inspection as
disclosed in Section~\ref{subsec:diagnostic_protocol}. We compare complete
detectors, conditional descriptor inputs and transfer to an excluded dataset.

\subsection{Pooled comparisons and evaluation choices (RQ1)}
\label{subsec:pooled_comparisons}

Table~\ref{tab:baselines} compares MDFF with the single-descriptor and concatenation baselines. MDFF's macro AUC of $0.882\pm0.006$ is well above the
spatial-only and frequency-only means of $0.734$ and $0.715$. CLIP, however,
already reaches $0.876\pm0.001$, the highest mean among the individual descriptors;
naive concatenation reaches $0.866\pm0.007$. The difference between MDFF and CLIP
is therefore much smaller than either model's margin over the other individual
feature sources. 

MDFF has about 19 times as many trainable parameters
as the CLIP-only head, a difference of 6.64 million parameters
(Sections~\ref{subsec:diagnostic_protocol} and
\ref{subsec:implementation_reproducibility}). The comparison combines
changes in the supplied features and head capacity. The seed-42 condition C supplies only CLIP to the MDFF
head yet scores $0.018$ above the CLIP-only head, compared with $0.010$ for full
MDFF on that seed. A larger difference occurs here without either added descriptor.

Table~\ref{tab:metric_comparison} shows that the detector ordering also depends
on the metric. MDFF exceeds CLIP-only in mean macro AUC by $0.006$ and
frame-weighted AUC by $0.003$, but has lower frame-weighted accuracy by $0.003$
and pooled F1 by $0.002$. Concatenation has the lowest macro AUC of these three
heads but the highest pooled AUC, frame-weighted accuracy and pooled F1. AUC
measures score-based discrimination; accuracy and F1 describe behaviour at the
chosen decision threshold.

MDFF exceeds the CLIP-only head
in two of three seeds and concatenation in all three. MDFF scores lower than
CLIP on seed 456, so its small mean margin is not consistent across runs.

The mean difference is uneven across dataset groups. Relative to the CLIP-only
head, MDFF changes test AUC by $+0.036$ on the FF++ group, $+0.006$ on Celeb-DF,
$-0.019$ on DFDC and $+0.001$ on HiDF. DFDC is the only group with the same
MDFF--CLIP ordering in every seed on both test and validation splits: MDFF is
lower by $0.019$ on average in testing and $0.025$ in validation. The FF++-group
margin is positive in all test seeds but only two validation seeds, with a
validation mean of $+0.006$. This split dependence qualifies the test gain;
the relevant design limits are discussed in Section~\ref{subsec:validity_limits}.

\begin{table}[!htbp]
\mdfftablesetup
\caption{Feature-baseline AUCs on the pooled test split (mean $\pm$ seed standard deviation)}
\label{tab:baselines}
\label{tab:main_results}
\centering
\setlength{\tabcolsep}{1.5pt}
\begin{tabular}{@{}>{\raggedright\arraybackslash}p{0.15\linewidth}>{\centering\arraybackslash}p{0.16\linewidth}>{\centering\arraybackslash}p{0.16\linewidth}>{\centering\arraybackslash}p{0.16\linewidth}>{\centering\arraybackslash}p{0.16\linewidth}>{\centering\arraybackslash}p{0.16\linewidth}@{}}
\toprule
\textbf{Method} & \textbf{FF++ group} & \textbf{Celeb-DF} & \textbf{DFDC} & \textbf{HiDF}
& \textbf{Macro AUC} \\
\midrule
Spatial-only (frozen ImageNet Xception) & $0.492\pm0.010$ & $0.657\pm0.031$ & $0.893\pm0.006$ & $0.895\pm0.002$ & $0.734\pm0.008$ \\
Frequency-only (FFT) & $0.611\pm0.004$ & $0.653\pm0.003$ & $0.685\pm0.007$ & $0.913\pm0.001$ & $0.715\pm0.002$ \\
CLIP-only head & $0.714\pm0.002$ & $0.824\pm0.008$ & $0.983\pm0.001$ & $0.983\pm0.0001$ & $0.876\pm0.001$ \\
Naive concatenation & $0.727\pm0.011$ & $0.779\pm0.033$ & $0.974\pm0.002$ & $0.985\pm0.001$ & $0.866\pm0.007$ \\
MDFF (uniform sampling) & $0.751\pm0.006$ & $0.830\pm0.023$ & $0.963\pm0.003$ & $0.984\pm0.0004$ & $0.882\pm0.006$ \\
MDFF (WRS) & $0.687\pm0.045$ & $0.829\pm0.017$ & $0.962\pm0.001$ & $0.978\pm0.002$ & $0.864\pm0.010$ \\
\bottomrule
\end{tabular}
\par\vspace{1mm}
{\tablefootnotefont\raggedright The pooled test split contains 38,383 frames. Means and population standard
deviations use three seeds; macro AUC is the unweighted mean across four groups. Macro-AUC ranges: MDFF under uniform sampling $0.8742$ to $0.8876$; CLIP-only head
$0.8744$ to $0.8777$. The trainable heads differ. HiDF standard deviations are
shown to four decimals where three-decimal rounding would give zero.
\par}
\end{table}

\begin{table}[!htbp]
\mdfftablesetup
\caption{Metric dependence of pooled detector comparisons (three-seed means)}
\label{tab:metric_comparison}
\centering
\setlength{\tabcolsep}{3pt}
\begin{tabular}{@{}>{\raggedright\arraybackslash}p{0.36\linewidth}cccc@{}}
\toprule
\textbf{Metric} & \textbf{MDFF} & \textbf{CLIP-only} & \textbf{$\Delta$} & \textbf{Concat.} \\
\midrule
Macro AUC & 0.882 & 0.876 & $+0.006$ & 0.866 \\
Frame-weighted AUC & 0.936 & 0.934 & $+0.003$ & 0.935 \\
Pooled AUC & 0.969 & 0.969 & $+0.001$ & 0.970 \\
Macro accuracy & 0.871 & 0.872 & $-0.001$ & 0.867 \\
Frame-weighted accuracy & 0.917 & 0.920 & $-0.003$ & 0.923 \\
Macro balanced accuracy & 0.784 & 0.783 & $+0.001$ & 0.769 \\
Dataset-mean F1 (fake) & 0.909 & 0.911 & $-0.001$ & 0.909 \\
Pooled F1 & 0.934 & 0.936 & $-0.002$ & 0.939 \\
\bottomrule
\end{tabular}
\par\vspace{1mm}
{\tablefootnotefont\raggedright All detectors use uniform sampling and the same pooled test split.
$\Delta$ is mean MDFF minus mean CLIP-only performance, computed before rounding.
Macro metrics weight the four groups equally; frame-weighted metrics weight by
frame count; pooled metrics combine all frames. Dataset-mean F1 averages the
four groups' fake-class F1 scores. Thresholded metrics use $0.5$ and fake as the
positive class. Seed variation in AUC is given in Table~\ref{tab:baselines};
uniform/WRS aggregate metrics and their seed variation remain in
Appendix~\ref{app:wrs_metrics}.
\par}
\end{table}

For the same seed-42 checkpoint, macro AUC is $0.884$, frame-weighted AUC
is $0.935$ and pooled AUC is $0.968$, a spread of $0.084$ without changing
predictions. The pooled statistic includes real--fake comparisons across dataset
boundaries and therefore does not imply equally strong discrimination within
each group. Across three seeds, mean FF++-group accuracy is $0.830$ but mean
balanced accuracy is $0.600$ at threshold $0.5$; the seed-42 model recognises
only 259 of 999 real frames.
The complete sampling, thresholded-metric, AP and diagnostic-curve records are
given in Appendix~\ref{app:wrs_metrics}.

The MDFF--CLIP ordering also depends on whether test or validation is examined.
Validation selected checkpoints by pooled F1, so its AUCs are descriptive rather
than independent confirmation. Detailed seed and partition comparisons are
reported in Appendix~\ref{subsec:split_sensitivity}.

\subsection{Exploratory input and component diagnostics (RQ2)}
\label{subsec:exploratory_diagnostics}

Within the full MDFF architecture, frequency with CLIP (FC) scores $0.903$ in
macro AUC, CLIP input alone (C) $0.893$, and all three inputs (SFC) $0.884$ on
seed 42. Table~\ref{tab:input_contrasts} compares conditional descriptor additions;
Appendix~\ref{app:diagnostic_details} contains all seven configurations and
their per-dataset results.

With CLIP supplied, Xception additions change test macro AUC by $-0.037$ for
C to SC and $-0.019$ for FC to SFC. Radial-spectrum additions change it by
$+0.011$ for C to FC and $+0.029$ for SC to SFC. All four directions recur on
validation. The frequency additions nevertheless lower AUC on DFDC on both
splits, despite increasing it on the other groups. Other pairings differ:
frequency lowers AUC without CLIP, while spatial input raises it when added
to frequency alone. These are conditional comparisons of the tested inputs.

Each condition was trained once and selected by pooled validation F1. Agreement
on validation therefore describes consistency rather than independent replication.
Input conditions also differ in dropout exposure, and checkpoint selection and
optimisation can affect the contrasts. Component variants produce gains and losses,
with several directions changing between test and validation. They do not establish
a reliable component ordering; full records are in
Appendix~\ref{app:diagnostic_details}.

\begin{table}[!htbp]
\mdfftablesetup
\caption{Conditional descriptor additions within MDFF (seed 42)}
\label{tab:input_contrasts}
\centering
\begin{tabular}{llcc}
\toprule
\textbf{Added descriptor} & \textbf{Condition change} & \textbf{Test $\Delta$ AUC} & \textbf{Validation $\Delta$ AUC} \\
\midrule
Frequency & C$\rightarrow$FC & $+0.011$ & $+0.007$ \\
Frequency & SC$\rightarrow$SFC & $+0.029$ & $+0.018$ \\
Frequency & S$\rightarrow$SF & $-0.021$ & $-0.004$ \\
Xception & C$\rightarrow$SC & $-0.037$ & $-0.036$ \\
Xception & FC$\rightarrow$SFC & $-0.019$ & $-0.025$ \\
Xception & F$\rightarrow$SF & $+0.077$ & $+0.057$ \\
CLIP & S$\rightarrow$SC & $+0.120$ & $+0.117$ \\
CLIP & F$\rightarrow$FC & $+0.266$ & $+0.221$ \\
CLIP & SF$\rightarrow$SFC & $+0.170$ & $+0.139$ \\
\bottomrule
\end{tabular}
\par\vspace{1mm}
{\tablefootnotefont\raggedright Each difference subtracts the source condition from the destination
condition using unrounded macro AUCs. S, F and C denote spatial, frequency and
CLIP inputs; architecture is unchanged. Validation selected checkpoints by pooled
F1 and is not an independent confirmation split. Effective domain-dropout
exposure changes with supplied inputs. The full MDFF test AUC spans $0.013$
across three seeds; this range is a descriptive scale, not a significance threshold.
\par}
\end{table}

\subsection{Cross-dataset evaluation (RQ3)}
\label{subsec:unseen_transfer}

Table~\ref{tab:loo} reports testing on each dataset excluded from final fitting,
using settings inherited from preliminary multi-dataset development. Mean AUC
is $0.669$ for MDFF and $0.659$ for CLIP-only. MDFF is higher in three of four
dataset means and nine of twelve fold--seed pairs; its overall mean advantage
is $+0.010$. The $0.034$ standard deviation in its mean row describes variation
across held-out dataset means, not training seeds.

MDFF's mean is $0.213$ below its pooled macro AUC, compared with $0.217$ for
CLIP-only. These differences involve refitted heads, different training pools
and different test compositions; they are not controlled estimates of a shift
effect. Nor do the mean gaps describe every dataset: spatial-only FF++ AUC is
$0.492$ in pooled testing and $0.589$ under exclusion, with different test sets.
Supporting per-group gaps, thresholded results and interpretation are retained
in Appendix~\ref{app:wrs_metrics}.

Excluding HiDF removes direct within-HiDF source reuse from final fitting,
but the lower AUC cannot isolate its effect from the changed compositions.
Earlier tuning also used videos from the eventual excluded groups. Pooled
scores are therefore insufficient evidence of unfamiliar-source performance,
consistent with the evaluation distinction emphasised by
DeepfakeBench and Deepfake-Eval-2024~\citep{yan2023deepfakebench,chandra2025deepfakeeval}.

\begin{table}[!htbp]
\mdfftablesetup
\caption{Leave-one-dataset-out AUC on the excluded dataset (mean $\pm$ standard deviation)}
\label{tab:loo}
\centering
\begin{tabular}{lccc}
\toprule
\textbf{Excluded dataset} & \textbf{MDFF} & \textbf{CLIP-only} & \textbf{Spatial-only} \\
\midrule
FF++ group & $0.686\pm0.002$ & $0.679\pm0.005$ & $0.589\pm0.003$ \\
Celeb-DF & $0.618\pm0.026$ & $0.602\pm0.008$ & $0.569\pm0.019$ \\
DFDC & $0.664\pm0.016$ & $0.631\pm0.005$ & $0.562\pm0.019$ \\
HiDF & $0.709\pm0.045$ & $0.725\pm0.005$ & $0.559\pm0.014$ \\
\midrule
Mean & $0.669\pm0.034$ & $0.659\pm0.047$ & $0.570\pm0.012$ \\
\bottomrule
\end{tabular}
\par\vspace{1mm}
{\tablefootnotefont\raggedright Each row evaluates its excluded dataset using settings inherited from
preliminary multi-dataset development. Per-dataset $\pm$ values are population standard deviations over
three seeds; the ``Mean'' row averages the four held-out-dataset means, and its
$\pm$ value is the cross-dataset population standard deviation.
\par}
\end{table}

Supporting gate-weight, calibration and fitting analyses are provided in
Appendix~\ref{app:additional_diagnostics}. Reconstructed loss curves are consistent
with overfitting but do not identify the contribution of a descriptor or head
component.

\subsection{Contribution of the added descriptors}
\label{subsec:descriptor_synthesis}

The baseline and input-suppression experiments answer different questions.
Baseline comparisons change both the descriptors and the trainable head, whereas
input suppression retains the MDFF architecture but changes descriptor content
and dropout exposure. Neither comparison isolates the contribution of an added
descriptor. The frequency-plus-CLIP results identify a combination worth testing
with matched dropout and repeated seeds. Rankings also vary with the metric and
dataset, so the present evidence does not support a general claim that fusion
improves on frozen CLIP.

\section{Limitations and future work}
\label{sec:limitations}
\label{subsec:validity_limits}

The selected subsets and source-content overlap limit comparison with standard
benchmarks. The FF++ group lacks DFD originals, and DFDC retention may exclude
difficult samples. Some final test videos and
LOO datasets had already informed preliminary tuning, while the main sampling
configuration was chosen after test inspection. The findings concern this corpus
and frame-level task; external detectors were not retrained under the same
protocol. They do not establish that spatial or frequency evidence is generally
ineffective.

Even within this corpus, the comparisons do not isolate the value of an added
descriptor. Dedicated baselines use different heads, and input-suppression runs
retain all MDFF branches while changing dropout exposure. Checkpoints are selected
by pooled validation F1, dominated by HiDF, whereas the primary macro AUC weights
groups equally. The suppression diagnostics use one seed; the main results use
three seeds on one split. Without per-sample scores, seed variation cannot supply the
missing paired, source-clustered uncertainty estimates. The small full-model
margin therefore remains exploratory.

Future comparisons should use data excluded from all development decisions,
with repeated seeds, matched heads and matched dropout exposure. Splits should
group related source content; revisiting the FF++/DFD composition and using the
full Celeb-DF corpus with its official split would address key coverage limits.
Actor-disjoint DFDC splits would help assess identity overlap. Saving per-sample
scores, source identifiers and training logs would support uncertainty and
calibration analyses. Scores regenerated from archived checkpoints should first
reproduce the saved aggregate results.

\section{Conclusion}
\label{sec:conclusion}

The pooled results do not establish a benefit attributable to adding descriptors
beyond frozen CLIP. MDFF reaches macro AUC $0.882\pm0.006$ against
$0.876\pm0.001$ for the CLIP-only head, with the ordering reversed in one seed.
It has lower frame-weighted accuracy and pooled F1. Supplying CLIP alone to the
larger MDFF head also produces a larger observed margin than full fusion, so
complete-detector differences cannot establish the value of added descriptors.

In the single-seed input comparisons, Xception additions with CLIP lower macro
AUC and radial-spectrum additions raise it; both patterns recur on selected
validation checkpoints. The frequency additions nevertheless lower AUC on DFDC.
Dropout exposure, optimisation and checkpoint selection remain intertwined with
these conditional comparisons.

Excluded-dataset means are $0.669$ for MDFF and $0.659$ for CLIP-only, each about
$0.21$ below pooled testing under different training and test compositions.
The findings remain exploratory. Repeated comparisons with matched heads and
dropout, using data excluded from all preliminary development, are needed to
assess the radial descriptor's contribution.

\backmatter
\section*{Statements and Declarations}

\subsection*{Data and code availability}

The source images and videos come from FaceForensics++, including
DeepFakeDetection, Celeb-DF, DFDC, and
HiDF~\citep{rossler2019faceforensics,google2019dfd,li2020celeb,dolhansky2020dfdc,kang2025hidf}.
Access to these datasets is governed by their maintainers' terms. The planned
project release described in Section~\ref{subsec:implementation_reproducibility}
is intended to provide the code, split manifests, normalisation statistics,
aggregate results and supporting artifacts, subject to applicable redistribution
terms. Source images and videos will remain with the dataset providers. The
authors will provide an anonymised repository for peer review and make it public
if required by the journal. The authors plan to release their original project
code under the MIT License.

\subsection*{Ethics approval and dataset use}

This study reuses facial images and videos from existing research datasets; it
does not recruit participants or collect new recordings. Formal institutional
ethics review was not required for this secondary analysis. The authors confirm
that they obtained and used each dataset
in accordance with its applicable terms.

\subsection*{Consent to participate and publish}

This secondary analysis involved no participant recruitment or new recordings.
The manuscript contains no identifiable participant images or individual-level
records; access to the source media remains governed by the dataset providers' terms.

\subsection*{Funding}

This work received no grant funding.

\subsection*{Competing interests}

The authors declare no competing interests.

\subsection*{Author contributions}

The first four authors are listed alphabetically by first name. Subarna Shakya
supervised the work.

\subsection*{Author contact information}

\noindent Ashish Pandey\textsuperscript{*}: \href{mailto:079bct023.ashish@pcampus.edu.np}{\nolinkurl{079bct023.ashish@pcampus.edu.np}}.\par
\noindent Sandesh Kuikel: \href{mailto:078bct076.sandesh@pcampus.edu.np}{\nolinkurl{078bct076.sandesh@pcampus.edu.np}}.\par
\noindent Shreya Upreti: \href{mailto:078bct086.shreya@pcampus.edu.np}{\nolinkurl{078bct086.shreya@pcampus.edu.np}}.\par
\noindent Subash Kandel: \href{mailto:078bct091.subash@pcampus.edu.np}{\nolinkurl{078bct091.subash@pcampus.edu.np}}.\par
\noindent Subarna Shakya: \href{mailto:drss@ioe.edu.np}{\nolinkurl{drss@ioe.edu.np}}.\par
\smallskip\noindent\textsuperscript{*}Corresponding author.\par

\subsection*{Use of AI-assisted tools}

OpenAI Codex assisted with literature searches, manuscript organisation,
language editing, and LaTeX preparation. The authors reviewed the AI-assisted
text and take responsibility for the manuscript's accuracy and interpretation.

\subsection*{Related versions}

No related version has been publicly posted, published, or submitted elsewhere.

\FloatBarrier
\appendix

\section{Dataset inventories and splits}
\label{app:dataset}

\subsection{Pooled split and class support}

Tables~\ref{tab:split_counts} and \ref{tab:split_balance} give the dataset and
class counts for the pooled split defined in Section~\ref{subsec:split_design}.

\begin{table}[!htbp]
\mdfftablesetup
\caption{Retained frames by dataset and split}
\label{tab:split_counts}
\centering
\begin{tabular}{lrrrr}
\toprule
\textbf{Dataset group} & \textbf{Train} & \textbf{Validation} & \textbf{Test} & \textbf{Total} \\
\midrule
FF++ group & 23,683 & 3,397 & 6,752 & 33,832 \\
Celeb-DF & 1,789 & 255 & 514 & 2,558 \\
DFDC & 29,559 & 4,293 & 8,490 & 42,342 \\
HiDF & 79,266 & 11,251 & 22,627 & 113,144 \\
\midrule
\textbf{Total} & \textbf{134,297} & \textbf{19,196} & \textbf{38,383} & \textbf{191,876} \\
\bottomrule
\end{tabular}
\end{table}

\begin{table}[!htbp]
\mdfftablesetup
\caption{Frame-level class balance by split}
\label{tab:split_balance}
\centering
\begin{tabular}{lrrrr}
\toprule
\textbf{Split} & \textbf{Source Items} & \textbf{Real Frames} & \textbf{Fake Frames} & \textbf{Fake:Real} \\
\midrule
Train & 68,178 & 50,918 & 83,379 & 1.64:1 \\
Validation & 9,740 & 7,307 & 11,889 & 1.63:1 \\
Test & 19,480 & 14,576 & 23,807 & 1.63:1 \\
\midrule
\textbf{Total} & \textbf{97,398} & \textbf{72,801} & \textbf{119,075} & \textbf{1.64:1} \\
\bottomrule
\end{tabular}
\end{table}

Table~\ref{tab:test_support} provides the frame and source-item support for the
pooled test partition.

\begin{table}[!htbp]
\mdfftablesetup
\caption{Class-specific support in the pooled test partition}
\label{tab:test_support}
\centering
\setlength{\tabcolsep}{2.5pt}
\begin{tabular}{@{}>{\raggedright\arraybackslash}p{0.30\linewidth}*{4}{>{\centering\arraybackslash}p{0.16\linewidth}}@{}}
\toprule
\textbf{Dataset group} & \textbf{Fake frames} & \textbf{Real frames} & \textbf{Fake items} & \textbf{Real items} \\
\midrule
FF++ group & 5,753 & 999 & 1,199 & 200 \\
Celeb-DF & 336 & 178 & 68 & 36 \\
DFDC & 7,139 & 1,351 & 1,929 & 347 \\
HiDF & 10,579 & 12,048 & 7,121 & 8,580 \\
\bottomrule
\end{tabular}
\par\vspace{1mm}
{\tablefootnotefont\raggedright A source item is a video or, for HiDF still images, an image.
AUC is computed over frames; multiple frames from an item need not be independent.
The partition contains 38,383 frames from 19,480 source items.\par}
\end{table}

\FloatBarrier
\subsection{HiDF source-content audit}

The HiDF source-image audit matches literal filename tokens comprising
\texttt{c} or \texttt{f} followed by exactly five digits, retaining the prefix and
leading zeros. It checks each unique test source item against tokens in the
training items, without using validation items. Of 15,701 test items, 15,619 have
at least one token of this form; the remaining 82 are real-video items and remain
in the denominator. Shared tokens occur in 7,170 of 8,580 real items (83.6\%) and
6,993 of 7,121 fake items (98.2\%), or 14,163 items overall (90.2\%). Of the real
test items, 7,142 match tokens in training fake items and 688 match training real
items. Of the fake test items, 6,533 match training real items and 5,924 match
training fake items. For each test class, matches to the two training labels
overlap: 660 real and 5,464 fake test items match both training labels. The
corresponding training-label match counts therefore cannot be added.

The documentation defines the token format for source images; it does not define
base-video IDs in the same namespace. The all-item calculation above is therefore
a literal-token check. Restricting the audit to still images on both sides gives
6,311 of 7,706 real test stills matching training fake stills and 5,682 of 6,250
fake test stills matching training real stills. Under the documented base/target
filename convention, these still-image matches indicate shared source images
across labels. They do not establish identical pixels, person identities or the
direction or size of any effect on the detector's scores.

\subsection{Source inventories and dataset provenance}

The c23 FF++/DFD group~\citep{rossler2019faceforensics,google2019dfd} contains
6,994 retained source items: 999 original videos, 1,000 each from Deepfakes,
Face2Face, FaceSwap, FaceShifter, and NeuralTextures, and 995 DFD fake videos.
In the test split, DFD contributes 882 of the 5,753 fake frames (15.3\%) and 218 of
the 1,199 fake source items (18.2\%). DFD fakes come from a different acquisition pipeline from the FF++ YouTube
originals used for the real class. This distinction underlies the class-source
imbalance noted in Section~\ref{subsec:data_preprocessing}.

The Celeb-DF test-list subset~\citep{li2020celeb} contains 178 real and 340
synthesised videos. Extraction retains 2,558 frames, or 4.94 per video; its
internal partitions are listed in Table~\ref{tab:split_counts}.

DFDC is an actor-based collection with multiple manipulation
methods~\citep{dolhansky2020dfdc}. Compute constraints restricted this study to
training-set partitions 0, 10, 26, 30, and 49, which contribute 1,273, 3,051,
2,248, 1,935, and 2,871 included source items, respectively. Together they yield
42,342 frames from 11,378 included items, or 3.72 frames per item. The pipeline log
records losses of 154 of 1,887 real items (8.2\%) and 797 of 10,442 fake items
(7.6\%). The split manifests identify the included items. As noted in
Section~\ref{subsec:data_preprocessing}, the failure logs do not distinguish
decoding from face-detection losses or establish the difficulty of omitted items.

HiDF contains still images and videos of real and manipulated
faces~\citep{kang2025hidf}. We downloaded the four data archives and
\texttt{metadata.csv} from Zenodo record 16140829 on 12 July
2026~\citep{hidf2025zenodo}. The loader records 38,582 real-image files,
31,249 fake-image files and 4,361 videos per label. The real-image entries include
42 IDs that each occur under two filename extensions, leaving 38,540 unique IDs;
all are listed in the metadata. Fake-image filenames encode a base and target
source ID, so the image classes do not have a one-to-one file correspondence.
The file counts differ from those listed in the project
documentation~\citep{hidf2025documentation}.

The final manifests retain all unique real-image IDs and all video items,
but omit three fake-image IDs from the loader. The resulting 69,786 still-image
items comprise 38,540 real and 31,246 fake items, each contributing one crop.
The 8,722 video items contribute 43,358 frames, or 4.97 per video. Together they
yield the 113,144 HiDF frames reported in Table~\ref{tab:source_counts}.

HiDF's mixed modalities prevent direct comparison of its overall frames-per-item
yield with the video-only groups. Table~\ref{tab:source_counts} defines the yield
denominators; the class-wise exclusions above instead count loaded items without
a complete feature set.

\section{Preprocessing and training implementation}
\label{app:implementation}

This appendix records the implementation of the protocol summarised in
Section~\ref{sec:experimental_protocol}.

\subsection{Face crops and feature construction}

Videos are sampled at $F=5$ uniform frame indices. Face detection uses OpenCV's
single-shot detector (SSD) with a ResNet-10 backbone, a $300\times300$ input blob, mean subtraction
$[104.0,177.0,123.0]$, and confidence threshold $0.4$~\citep{bradski2000opencv}.
For the highest-confidence detection, a margin equal to 15\% of the longer box
side, rounded down to whole pixels, is added on each side and clipped to the
frame boundaries. The resulting crop is resized directly to $299\times299$ with
Lanczos resampling, so a non-square crop changes aspect ratio. HiDF still images
follow the same crop path without temporal sampling. Video decoding tries
OpenCV, then imageio, and finally direct PyAV. The imageio reader first uses its
PyAV backend and falls back to FFmpeg if that call raises an exception.

Table~\ref{tab:preprocess_config} summarises the extraction settings.

\begin{table}[!htbp]
\mdfftablesetup
\caption{Preprocessing and feature configuration}
\label{tab:preprocess_config}
\centering
\begin{tabular}{ll}
\toprule
\textbf{Parameter} & \textbf{Value} \\
\midrule
Frames per video & 5 uniform frames \\
Face detector / threshold & OpenCV SSD ResNet-10 / 0.4 \\
Face crop size & $299\times299$ \\
Bounding-box margin & 15\% of the longer box side, added on each side \\
Video decoder fallback order & OpenCV; imageio (PyAV/FFmpeg); direct PyAV \\
Spatial / frequency / CLIP dimensions & 2048 / 128 / 768 \\
\bottomrule
\end{tabular}
\end{table}

The two neural feature sources use their pretrained input transformations.
Xception is loaded from timm~\citep{wightman2019timm}; global average pooling
produces $\mathbf{f}_s\in\mathbb{R}^{2048}$. Its input normalisation is
\begin{equation}
\hat{\mathbf{x}} = \frac{\mathbf{x}-\boldsymbol{\mu}_s}{\boldsymbol{\sigma}_s},
\quad
\boldsymbol{\mu}_s=\boldsymbol{\sigma}_s=[0.5,0.5,0.5].
\label{eq:spatial_norm}
\end{equation}
The CLIP ViT-B/32 encoder is loaded from timm with OpenAI
weights~\citep{wightman2019timm,radford2021clip}. The model's evaluation transform
produces $224\times224$ inputs; the
normalisation constants in the following display are rounded:
\begin{equation}
\hat{\mathbf{x}}
\approx
\frac{\mathbf{x}-[0.481,0.458,0.408]}{[0.269,0.261,0.276]}.
\label{eq:clip_norm}
\end{equation}
CLIP ViT-B/32 replaced a DINOv2 implementation affected by xFormers compatibility
problems in the CPU-only preprocessing environment. Its cached 768-dimensional
pre-projection output matches the CLIP input of the fusion head. We did not
compare CLIP variants. CLIP image preprocessing uses timm's
\texttt{resolve\_model\_data\_config} and \texttt{create\_transform} with
\texttt{is\_training=False}.

For the frequency descriptor, torchvision converts each crop to grayscale. A
separable periodic Hann window is applied before a two-dimensional discrete
Fourier transform (DFT), and the spectrum is shifted to place zero frequency at
the centre. The power spectrum $P(u,v)=|\mathcal{F}(u,v)|^2$ is averaged over 149
integer-radius annuli $\mathcal{A}_r$, with $r=0,\ldots,148$, within the crop's
inscribed circle:
\begin{equation}
\bar{P}(r)=\frac{1}{|\mathcal{A}_r|}\sum_{(u,v)\in\mathcal{A}_r}P(u,v).
\label{eq:azimuthal}
\end{equation}
The radial profile is transformed with $\log(1+\bar{P}(r))$ and linearly
interpolated to 128 values. This follows the radial-spectrum approach used in
frequency-based detection~\citep{durall2019unmasking}.

\subsection{Scaling, loss and augmentation}

After the image-level processing in Section~\ref{subsec:input_configuration},
means and standard deviations are estimated separately for each feature
dimension from up to 10,000 training samples, drawn without replacement using
NumPy's RandomState with seed 42. Non-finite descriptor entries are replaced
with zero before applying the training-derived z-score transformation:
\begin{equation}
\mathbf{f}_i^{\mathrm{norm}}
=
\frac{\mathbf{f}_i-\boldsymbol{\mu}^{\mathrm{train}}_i}
{\boldsymbol{\sigma}^{\mathrm{train}}_i+10^{-8}},
\quad i\in\{s,q,c\}.
\label{eq:zscore}
\end{equation}
The saved standard-deviation arrays include the $10^{-8}$ stabiliser in
Eq.~\eqref{eq:zscore}. LOO experiments recompute the statistics from each LOO
training pool using the same procedure, so the excluded dataset does not
influence normalisation.

Training uses focal
loss with $\gamma=2.0$~\citep{lin2017focal}, label smoothing $\epsilon=0.05$~\citep{szegedy2016rethinking}, and a training-split
positive-class weight in the binary cross-entropy (BCE) term:
\begin{equation}
\mathcal{L}
=
-\frac{1}{N}\sum_i (1-p_{t,i})^{\gamma}
\left[w_+\tilde{y}_i\log\hat{p}_i
+(1-\tilde{y}_i)\log(1-\hat{p}_i)\right],
\label{eq:focal}
\end{equation}
where $N$ is the number of examples over which the loss is averaged,
$\tilde{y}_i=(1-\epsilon)y_i+\epsilon/2$, and
$p_{t,i}=\hat{p}_i\tilde{y}_i+(1-\hat{p}_i)(1-\tilde{y}_i)$.
The implementation evaluates the weighted cross-entropy directly from logits
for numerical stability. Metric calculation uses probabilities
$\hat{p}=\sigma(z)$.

The positive-class weight is the ratio of real to fake training frames,
$w_+=N_{\mathrm{real}}/N_{\mathrm{fake}}$. In the pooled runs,
$w_+=50{,}918/83{,}379\approx0.611$, which down-weights the fake-class term.
This value is unchanged under WRS even though resampling changes the effective
class prevalence. Each LOO run computes the ratio from its own training pool.

After normalisation, feature-level Mixup is applied to each mini-batch
with probability $0.5$~\citep{zhang2018mixup}. A mixed batch uses one shared
coefficient $\lambda$ and one random permutation of its examples; $j$ denotes
the partner assigned to example $i$. The same pairing and coefficient apply to
all three descriptors and the labels:
\begin{align}
\lambda &\sim \mathrm{Beta}(0.3,0.3), \\
\mathbf{f}^{\mathrm{mix}}_{k} &=
\lambda\mathbf{f}_{k,i}+(1-\lambda)\mathbf{f}_{k,j},
\quad k\in\{s,q,c\}, \\
y^{\mathrm{mix}} &= \lambda y_i+(1-\lambda)y_j.
\end{align}
For a mixed sample, $y^{\mathrm{mix}}$ replaces $y_i$ in the label-smoothing
expression above; $\tilde{y}_i$ denotes the resulting smoothed target.

During training, domain dropout draws one mask per mini-batch, shared by all
samples in that batch. Each refined descriptor is independently marked for masking
with probability $p_d=0.15$, fixed throughout training. If all supplied descriptors
would be masked, one is chosen uniformly and kept. The resulting mask zeros
selected refined descriptors before projection. This follows modality-dropout regularisation for multi-stream
models~\citep{neverova2016moddrop}. Domain dropout is disabled at test time.

For the pooled validation-F1 selection rule in Section~\ref{subsec:training},
ties retain the earlier checkpoint. Early stopping is separate: training stops
after 12 successive epochs without an F1 improvement of at least $0.001$ over
its last qualifying best score.

Appendix~\ref{app:fusion_implementation} specifies the squeeze-and-excitation
(SE) refinement and the remaining fusion-head modules. Table~\ref{tab:train_hparams}
gives the full-model training settings.

\begin{table}[!htbp]
\mdfftablesetup
\caption{Training hyperparameters}
\label{tab:train_hparams}
\centering
\begin{tabular}{@{}>{\raggedright\arraybackslash}p{0.32\linewidth}>{\raggedright\arraybackslash}p{0.65\linewidth}@{}}
\toprule
\textbf{Parameter} & \textbf{Value} \\
\midrule
Optimiser & AdamW~\citep{loshchilov2017adamw}, $\eta_{\max}=3\times10^{-4}$, weight decay $10^{-4}$ \\
Schedule & 5-epoch warmup, cosine decay with minimum learning-rate ratio $10^{-2}$ \\
Batch size / maximum epochs & 128 / 50 \\
Checkpoint selection & Maximum pooled validation F1 (fake positive, threshold $0.5$) \\
Early stopping & Patience 12; minimum F1 improvement $0.001$ \\
Focal loss / label smoothing & $\gamma=2.0$ / $\epsilon=0.05$ \\
Domain dropout & $p_d=0.15$ \\
Network dropout & Fusion/domain-attention $0.3$; classifier $0.4/0.2$ \\
Mixup & $p=0.5$, $\mathrm{Beta}(0.3,0.3)$ \\
Gradient clipping & Maximum norm $1.0$ \\
Temperature & Learnable, initial $2.0$, minimum $0.5$ \\
Random seeds & 42, 123, 456 \\
\bottomrule
\end{tabular}
\end{table}

\subsection{Sampling and baseline head specifications}

WRS uses PyTorch's \texttt{WeightedRandomSampler} with inverse-dataset-frequency
weights. Both sampling configurations use the same model and optimisation settings.
Pooled validation F1 is $0.934$, $0.937$ and $0.937$ under uniform sampling, against $0.927$,
$0.929$ and $0.925$ with WRS for seeds 42, 123 and 456, respectively. Mean
validation macro AUC is $0.852$ under uniform sampling and $0.843$ with WRS.

The single-descriptor baselines and concatenation baseline use batch-normalised MLPs. Each applies
BN to its z-scored input, followed by two hidden linear layers with GELU
activations and dropout $0.4/0.2$, then a single-logit output.
The spatial head has widths $2048\rightarrow384\rightarrow192\rightarrow1$ and
865,025 trainable parameters; the frequency head has
$128\rightarrow64\rightarrow32\rightarrow1$ and 10,625 parameters; the CLIP
head has $768\rightarrow384\rightarrow192\rightarrow1$ and 370,945 parameters.
Naive concatenation joins the three descriptors into a 2,944-dimensional input
and applies the same pattern with widths
$2944\rightarrow768\rightarrow384\rightarrow1$, giving 2,563,329 parameters.

These heads use the shared baseline training recipe in
Section~\ref{subsec:diagnostic_protocol}. LOO spatial and CLIP baselines reuse
them with fold-specific data and normalisation
(Section~\ref{subsec:split_design}).

\subsection{Computing resources and retained artifacts}

Metrics are computed with scikit-learn. Training ran as
CERN HTCondor GPU batch jobs. The submission files request one GPU, four CPU
cores, 10 GB of memory and 12 GB of disk. The driver targets EL9 workers and
defaults to the CUDA-enabled LCG\_110\_cuda software view, with a fallback to
another compatible view. These are requested resources and script settings;
the available artifacts contain no execution or scheduler logs establishing the
GPU model, selected software view or exact runtime library versions.

The 7,008,917 trainable parameters (7.01 million) comprise approximately 0.52 million in spatial SE, 4.2 thousand in frequency SE, 2.36 million in CLIP residual
refinement, 3.74 million in fusion, and 0.37 million in the classifier. The effective output path contains
5,827,733 parameters (approximately 5.83 million); the inactive query/key
projections are identified in Section~\ref{subsec:implementation_reproducibility}
and derived in Appendix~\ref{app:fusion_implementation}.

The fusion head takes approximately 2.24 ms per sample at batch size 1 on CUDA
for the seed-42 checkpoint under uniform sampling and 2.25 ms for the WRS checkpoint,
excluding frozen feature extraction. The GPU model for these timings is not
recorded. The values characterise only the trainable fusion stack; end-to-end
latency would additionally include face detection and frozen feature extraction.

The receiver operating characteristic (ROC) and calibration curves were redrawn from saved vector figures; the
loss curves use coordinates digitised from a saved raster figure. Per-sample
scores and complete epoch histories were not retained. The calibration and loss
panels retain approximate coordinates; the ROC
curves retain their saved vector polylines.

The data and code availability statement specifies the planned release and
applicable access and redistribution terms.

\section{Fusion head implementation}
\label{app:fusion_implementation}

The equations specify the refinement and attention modules used by the fusion
operation in Section~\ref{subsec:fusion}. Here, $\mathbf{f}_i$ denotes the
normalised descriptor $\mathbf{f}_i^{\mathrm{norm}}$ from
Eq.~\eqref{eq:zscore}; the normalisation superscript is omitted in the equations
below. Additive biases are omitted where
present; the spatial SE layers are bias-free. The domain-logit expression also
omits training-time dropout, whose probability is given in
Table~\ref{tab:train_hparams}. 

\subsection{Refinement and projection}

The spatial branch uses
SE channel attention with reduction ratio
$r=16$~\citep{hu2018squeeze}:
\begin{equation}
\tilde{\mathbf{f}}_s
=
\mathbf{f}_s \odot
\sigma\!\left(\mathbf{W}_{s,2}\,\mathrm{ReLU}(\mathbf{W}_{s,1}\mathbf{f}_s)\right).
\label{eq:se_spatial}
\end{equation}
The frequency branch uses an analogous band-attention module with reduction ratio
$r=8$:
\begin{equation}
\tilde{\mathbf{f}}_q
=
\mathbf{f}_q \odot
\sigma\!\left(\mathbf{W}_{q,2}\,\mathrm{ReLU}(\mathbf{W}_{q,1}\mathbf{f}_q)\right).
\label{eq:band_attn}
\end{equation}
The CLIP module implements eight-head self-attention on a sequence containing
one feature vector. Each head therefore has a softmax weight of one. Its query
and key projections, comprising 1,181,184 parameters, do not influence the output.
The operation reduces to a residual affine transformation followed by layer
normalisation (LayerNorm):
\begin{equation}
\tilde{\mathbf{f}}_c
=
\mathrm{LayerNorm}\!\left(\mathbf{f}_c + \mathbf{W}_{c}\mathbf{f}_c\right).
\label{eq:semantic_refine}
\end{equation}
Here $\mathbf{W}_c=\mathbf{W}_o\mathbf{W}_v$ and biases are omitted. The
implemented affine map is
$\mathbf{W}_o(\mathbf{W}_v\mathbf{f}_c+\mathbf{b}_v)+\mathbf{b}_o$, where
$\mathbf{W}_v$ and $\mathbf{W}_o$ are the value and output projections.
The refined vectors are projected to a shared dimension $d=768$ using a linear
layer and batch normalisation (BN):
\begin{equation}
\hat{\mathbf{f}}_i=\mathrm{BN}(\mathbf{W}^{\mathrm{proj}}_i\tilde{\mathbf{f}}_i),
\quad i\in\{s,q,c\}.
\label{eq:proj}
\end{equation}
Each projected vector is then clamped elementwise to $[-100,100]$ before
domain-attention and fusion calculations.

\subsection{Domain attention}

Domain-attention logits are computed from the concatenated projected descriptors.
The block predicts one scalar per domain for each sample, following a
branch-weighting approach related to selective
kernels~\citep{li2019sknet}:
\begin{equation}
\boldsymbol{\ell}
=
\mathbf{W}^{\mathrm{attn}}_2
\mathrm{ReLU}\!\left(
\mathbf{W}^{\mathrm{attn}}_1
[\hat{\mathbf{f}}_s;\hat{\mathbf{f}}_q;\hat{\mathbf{f}}_c]
\right)\in\mathbb{R}^3.
\label{eq:domain_logits}
\end{equation}
With a learnable temperature $\tau$ initialised at $2.0$ and clamped to
$\tau\geq0.5$, the domain weights are
\begin{equation}
\boldsymbol{\alpha}
=
\mathrm{softmax}(\boldsymbol{\ell}/\tau)
=
[\alpha_s,\alpha_q,\alpha_c].
\label{eq:temp_softmax}
\end{equation}

These weights enter the fusion and classifier specified in
Section~\ref{subsec:fusion}.

\section{Additional evaluation records}
\label{app:wrs_metrics}

\subsection{Aggregate sampling metrics}

Table~\ref{tab:agg_metrics} adds sampling-specific seed variation to the
aggregate comparisons in Table~\ref{tab:metric_comparison}.

\begin{table}[!htbp]
\mdfftablesetup
\caption{Aggregate metrics on the pooled test split (mean $\pm$ seed standard deviation)}
\label{tab:agg_metrics}
\centering
\begin{tabular}{lcc}
\toprule
\textbf{Metric} & \textbf{Uniform sampling} & \textbf{WRS} \\
\midrule
Macro accuracy & $0.871\pm0.007$ & $0.861\pm0.003$ \\
Macro balanced accuracy & $0.784\pm0.002$ & $0.778\pm0.003$ \\
Frame-weighted accuracy & $0.917\pm0.002$ & $0.905\pm0.002$ \\
Dataset-mean F1 (fake positive) & $0.909\pm0.006$ & $0.902\pm0.002$ \\
Macro AUC & $0.882\pm0.006$ & $0.864\pm0.010$ \\
Frame-weighted AUC & $0.936\pm0.002$ & $0.921\pm0.007$ \\
\bottomrule
\end{tabular}
\par\vspace{1mm}
{\tablefootnotefont\raggedright The pooled test split contains 38,383 frames. Values summarise three seeds;
$\pm$ denotes population seed standard deviation. Macro accuracy, balanced
accuracy, and AUC average the four dataset groups.
Dataset-mean F1 averages their fake-class F1 scores.
\par}
\end{table}

A secondary accuracy summary weights each dataset group's frame accuracy by
its number of included test source items. The weights are 7.2\% for the FF++
group, 0.5\% for Celeb-DF, 11.7\% for DFDC, and 80.6\% for HiDF. This gives
$0.930\pm0.001$ under uniform sampling and $0.919\pm0.005$ with WRS, where the standard
deviations describe the same three training seeds. The aggregate is dominated by
HiDF and does not aggregate predictions within each source item.

\FloatBarrier
\subsection{Group metrics and diagnostic curves}

Table~\ref{tab:wrs_full} reports thresholded per-dataset-group metrics for the WRS
configuration averaged over the same three seeds.

\begin{table}[!htbp]
\mdfftablesetup
\caption{MDFF metrics on the pooled test split with WRS (mean $\pm$ seed standard deviation)}
\label{tab:wrs_full}
\centering
\setlength{\tabcolsep}{3pt}
\begin{tabular}{@{}>{\raggedright\arraybackslash}p{0.25\linewidth}>{\centering\arraybackslash}p{0.17\linewidth}>{\centering\arraybackslash}p{0.17\linewidth}>{\centering\arraybackslash}p{0.17\linewidth}>{\centering\arraybackslash}p{0.17\linewidth}@{}}
\toprule
\textbf{Metric} & \textbf{FF++ group} & \textbf{Celeb-DF} & \textbf{DFDC} & \textbf{HiDF} \\
\midrule
Accuracy & $0.802\pm0.015$ & $0.780\pm0.011$ & $0.934\pm0.006$ & $0.928\pm0.007$ \\
Balanced accuracy & $0.579\pm0.021$ & $0.732\pm0.010$ & $0.876\pm0.010$ & $0.927\pm0.007$ \\
Precision & $0.875\pm0.006$ & $0.798\pm0.010$ & $0.960\pm0.005$ & $0.933\pm0.004$ \\
Recall & $0.895\pm0.012$ & $0.889\pm0.033$ & $0.962\pm0.012$ & $0.911\pm0.014$ \\
F1 & $0.885\pm0.009$ & $0.841\pm0.011$ & $0.961\pm0.004$ & $0.922\pm0.008$ \\
AUC & $0.687\pm0.045$ & $0.829\pm0.017$ & $0.962\pm0.001$ & $0.978\pm0.002$ \\
\bottomrule
\end{tabular}
\par\vspace{1mm}
{\tablefootnotefont\raggedright The pooled test split contains 38,383 frames across four dataset groups.
Precision, recall, and F1 use fake as the positive class; the decision
threshold is $0.5$. Values are means and population standard deviations over
three training seeds.
\par}
\end{table}

\begin{figure}[!htbp]
    \centering
    \includegraphics[width=\textwidth]{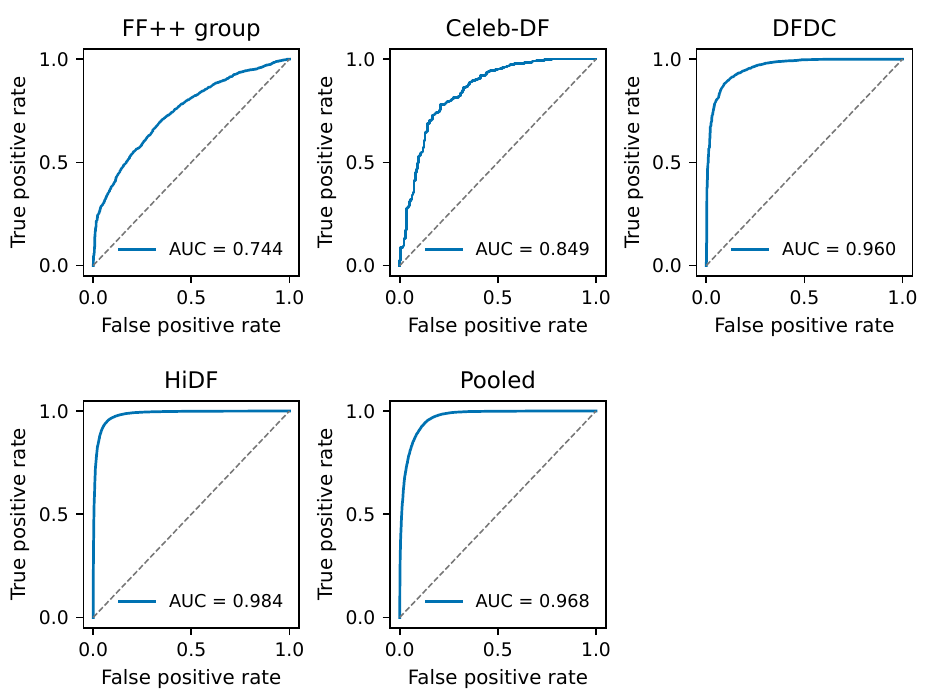}
    \caption{Per-group and pooled ROC curves for MDFF under uniform sampling (seed 42).
    The pooled curve combines all 38,383 test frames}
    \label{fig:roc}
\end{figure}

\begin{figure}[!htbp]
    \centering
    \includegraphics[width=\textwidth]{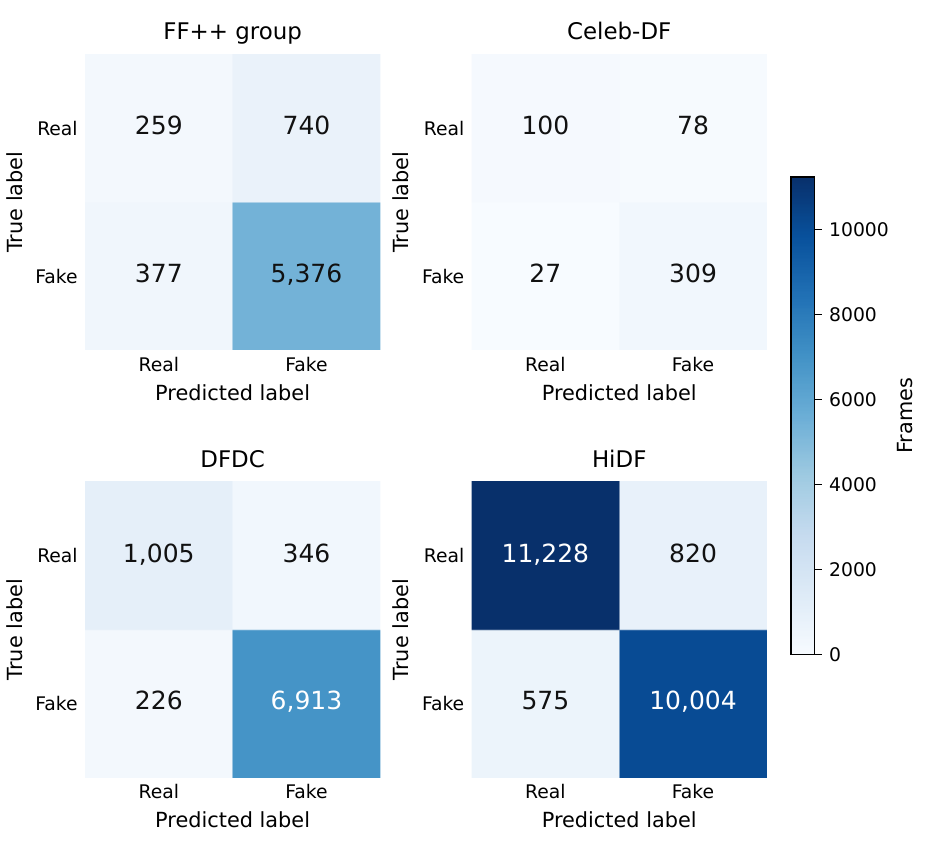}
    \caption{Confusion counts for MDFF under uniform sampling on the 38,383-frame pooled
    test split (seed 42, fake-probability threshold $0.5$). Rows are true labels
    and columns are predicted labels, ordered real then fake. All panels use
    the same colour scale}
    \label{fig:cm}
\end{figure}

Figures~\ref{fig:roc} and \ref{fig:cm} show the seed-42 ROC curves and confusion
counts under uniform sampling. The per-group AUC comparison is in
Table~\ref{tab:baselines}. WRS gives similar
AUCs on Celeb-DF and DFDC but lower means on the FF++ group and HiDF. HiDF
supplies 59.0\% of training frames, so sampling changes its relative exposure.
The selected sampling configuration and its development history are described in
Section~\ref{subsec:diagnostic_protocol}.

Table~\ref{tab:per_dataset_full} gives the thresholded metrics. The seed-42
FF++ confusion matrix misclassifies 740 of 999 real frames (about 74\%) as fake
(Fig.~\ref{fig:cm}).

Low specificity at this threshold occurs across all tested heads on the FF++
group. Three-seed mean specificity is $0.273$ for MDFF, $0.214$ for CLIP-only,
$0.211$ for concatenation, $0.112$ for frequency-only and $0.045$ for
spatial-only. The saved seed-42 MDFF score histograms show substantial overlap
between the two classes on this group, with the highest density of real-frame
scores near $0.6$, above the $0.5$ threshold. HiDF real-frame scores instead
concentrate near zero. The FF++-group AUC of $0.744$ indicates some ranking
ability despite the poor real-class recall at this operating point.

\begin{table}[!htbp]
\mdfftablesetup
\caption{MDFF metrics on the pooled test split under uniform sampling (mean $\pm$ seed standard deviation)}
\label{tab:per_dataset_full}
\centering
\setlength{\tabcolsep}{3pt}
\begin{tabular}{@{}>{\raggedright\arraybackslash}p{0.25\linewidth}>{\centering\arraybackslash}p{0.17\linewidth}>{\centering\arraybackslash}p{0.17\linewidth}>{\centering\arraybackslash}p{0.17\linewidth}>{\centering\arraybackslash}p{0.17\linewidth}@{}}
\toprule
\textbf{Metric} & \textbf{FF++ group} & \textbf{Celeb-DF} & \textbf{DFDC} & \textbf{HiDF} \\
\midrule
Accuracy & $0.830\pm0.012$ & $0.778\pm0.020$ & $0.936\pm0.003$ & $0.939\pm0.001$ \\
Balanced accuracy & $0.600\pm0.006$ & $0.735\pm0.010$ & $0.863\pm0.005$ & $0.939\pm0.001$ \\
Precision & $0.880\pm0.002$ & $0.803\pm0.004$ & $0.954\pm0.002$ & $0.936\pm0.009$ \\
Recall & $0.927\pm0.020$ & $0.875\pm0.042$ & $0.971\pm0.002$ & $0.934\pm0.009$ \\
F1 & $0.903\pm0.008$ & $0.837\pm0.019$ & $0.962\pm0.002$ & $0.935\pm0.001$ \\
AUC & $0.751\pm0.006$ & $0.830\pm0.023$ & $0.963\pm0.003$ & $0.984\pm0.0004$ \\
\bottomrule
\end{tabular}
\par\vspace{1mm}
{\tablefootnotefont\raggedright The pooled test split contains 38,383 frames across four dataset groups.
Precision, recall, and F1 use fake as the positive class; the decision
threshold is $0.5$. Values are means and population standard deviations over
three training seeds.
\par}
\end{table}

Table~\ref{tab:average_precision} gives the AP values transcribed from saved
figures; prevalence affects their interpretation.

\begin{table}[!htbp]
\mdfftablesetup
\caption{Average precision by dataset group (MDFF, seed 42)}
\label{tab:average_precision}
\centering
\begin{tabular}{lccc}
\toprule
\textbf{Dataset group} & \textbf{Fake prevalence} & \textbf{AP (uniform)} & \textbf{AP with WRS} \\
\midrule
FF++ group & 0.852 & 0.942 & 0.893 \\
Celeb-DF & 0.654 & 0.890 & 0.903 \\
DFDC & 0.841 & 0.991 & 0.989 \\
HiDF & 0.468 & 0.979 & 0.973 \\
Pooled & 0.620 & 0.977 & 0.958 \\
\bottomrule
\end{tabular}
\par\vspace{1mm}
{\tablefootnotefont\raggedright AP labels are transcribed from the two saved seed-42 test
precision--recall figures; per-sample scores were not regenerated. Fake is the
positive class. Fake prevalence is the precision reference for random ranking;
values come from the test manifest. The pooled row combines all 38,383 frames.
AP summaries for other seeds and baselines are unavailable.
\par}
\end{table}

\FloatBarrier
\subsection{Seed and partition sensitivity}
\label{subsec:split_sensitivity}

Table~\ref{tab:paired_deltas} records per-seed differences before the partition
comparisons in Table~\ref{tab:split_sensitivity}.

\begin{table}[!htbp]
\mdfftablesetup
\caption{Per-seed macro-AUC differences on the pooled test split}
\label{tab:paired_deltas}
\centering
\setlength{\tabcolsep}{4pt}
\begin{tabular}{@{}>{\raggedright\arraybackslash}p{0.1\linewidth}>{\centering\arraybackslash}p{0.18\linewidth}>{\centering\arraybackslash}p{0.31\linewidth}>{\centering\arraybackslash}p{0.31\linewidth}@{}}
\toprule
\textbf{Seed} & \textbf{MDFF} & \textbf{$\Delta$ vs CLIP} & \textbf{$\Delta$ vs concatenation} \\
\midrule
42 & 0.8843 & $+0.0099$ & $+0.0096$ \\
123 & 0.8876 & $+0.0099$ & $+0.0199$ \\
456 & 0.8742 & $-0.0018$ & $+0.0176$ \\
\bottomrule
\end{tabular}
\par\vspace{1mm}
{\tablefootnotefont\raggedright For each seed, $\Delta$ is MDFF under uniform sampling minus the separately trained
baseline on the same 38,383-frame pooled test split. Differences are computed
from unrounded per-seed macro AUCs before rounding
for display; they are descriptive comparisons, not significance tests.
\par}
\end{table}

Table~\ref{tab:baselines} gives the macro-AUC ranges and population seed standard
deviations. Using sample standard deviations instead gives $0.007$ for MDFF
and $0.002$ for CLIP-only. On the FF++ group, their population standard deviations
are $0.006$ and $0.002$, respectively. All describe training variation on the fixed split.

The same selected checkpoints also give different AUCs on the validation and
test partitions (Table~\ref{tab:split_sensitivity}). For Celeb-DF, mean MDFF AUC
is $0.830$ on test and $0.733$ on validation, whose real class contains only 18
videos, compared with 36 in testing. Test and validation macro AUC are
$0.882$ and $0.852$, respectively.
The mean MDFF--CLIP macro-AUC difference is $+0.003$ on validation, compared
with $+0.006$ on test. The per-seed difference is negative for seed 123 on
validation and seed 456 on test.
Validation pooled F1 determined checkpoint selection, so these validation AUCs
are conditioned on that selection. The contrasts describe sensitivity to the
two partitions; they do not estimate test-sampling uncertainty or establish
whether the small model difference is statistically distinguishable from zero.
That inference requires the score-level, clustered comparison described in
Section~\ref{subsec:metrics_uncertainty}.

\begin{table}[!htbp]
\mdfftablesetup
\caption{MDFF AUC on test and validation partitions (three-seed means)}
\label{tab:split_sensitivity}
\centering
\setlength{\tabcolsep}{3pt}
\begin{tabular}{@{}>{\raggedright\arraybackslash}p{0.27\linewidth}>{\centering\arraybackslash}p{0.16\linewidth}>{\centering\arraybackslash}p{0.20\linewidth}>{\centering\arraybackslash}p{0.29\linewidth}@{}}
\toprule
\textbf{Dataset group} & \textbf{Test AUC} & \textbf{Validation AUC} & \textbf{Validation items (fake/real)} \\
\midrule
FF++ group & 0.751 & 0.732 & 599/100 \\
Celeb-DF & 0.830 & 0.733 & 34/18 \\
DFDC & 0.963 & 0.957 & 965/173 \\
HiDF & 0.984 & 0.987 & 3,561/4,290 \\
Macro & 0.882 & 0.852 & -- \\
\bottomrule
\end{tabular}
\par\vspace{1mm}
{\tablefootnotefont\raggedright AUCs are frame-level metrics for the same three checkpoints on
disjoint source-item partitions. Validation pooled F1 selected each checkpoint;
validation AUC is therefore not an independent test estimate. Item counts give
class support, not the effective sample size for AUC uncertainty. Test support
is in Table~\ref{tab:test_support}.\par}
\end{table}

\FloatBarrier
\subsection{Excluded-dataset results and interpretation}

MDFF-minus-CLIP mean AUC differences are $+0.007$ for the FF++ group,
$+0.016$ for Celeb-DF, $+0.033$ for DFDC and $-0.016$ for HiDF. MDFF is higher
in two of three seeds in each group except DFDC, where it is higher in all three.
Its HiDF seeds score $0.647$, $0.727$ and $0.754$; the lowest is seed 123.

At the fixed $0.5$ threshold, MDFF's mean balanced accuracy on the excluded
dataset is $0.629$ for the FF++ group, $0.587$ for Celeb-DF, $0.608$ for DFDC
and $0.641$ for HiDF. 

Relative to pooled testing, mean MDFF AUC decreases by $0.064$ on the FF++
group, $0.212$ on Celeb-DF, $0.299$ on DFDC and $0.275$ on HiDF, computed before
rounding. The spatial-only mean difference is $0.164$ ($0.734$ to $0.570$).
The spatial-only FF++ comparison uses 33,832 excluded-dataset test frames
versus 6,752 pooled-test frames. Its DFDC AUC changes from $0.893$ to $0.562$
and HiDF AUC from $0.895$ to $0.559$. Since both training and test composition
change, these contrasts cannot isolate the effect of withholding training data.

Generator-dependent spectral properties could limit transfer of the radial
descriptor: high-frequency decay discrepancies can change with
upsampling operations~\citep{chandrasegaran2021closer}. A frequency-only LOO
comparison would test descriptor transfer, while attributing a loss to particular
generation or acquisition properties would require additional controls.

\section{Input and component diagnostic records}
\label{app:diagnostic_details}

\subsection{Input suppression}

Table~\ref{tab:domain_ablation} gives all seven input conditions and their
selected checkpoints. Table~\ref{tab:input_contrasts} in the main text reports
the conditional-addition contrasts.

Single-input MDFF conditions also differ from their dedicated-classifier
counterparts. On seed 42, the macro-AUC differences are $+0.013$ for S,
$-0.076$ for F and $+0.018$ for C, computed before rounding. The same radial
profile yields macro AUC $0.637$ through condition F but $0.713$ through the
dedicated frequency head.
On Celeb-DF, their AUCs are $0.480$ and $0.650$, yet at threshold $0.5$ they
predict fake for 509 and 514 of 514 frames, respectively. Poor real-class recall
at this operating point is shared by both, despite their different rankings.

The comparisons with dedicated classifiers change head design, descriptor
processing, dropout exposure and checkpoint selection; they do not isolate
those effects.

\begin{table}[!htbp]
\mdfftablesetup
\caption{Fixed-architecture input suppression on the pooled test split (seed 42, uniform sampling)}
\label{tab:domain_ablation}
\centering
\setlength{\tabcolsep}{2.5pt}
\begin{tabular}{@{}>{\raggedright\arraybackslash}p{0.25\linewidth}>{\centering\arraybackslash}p{0.135\linewidth}>{\centering\arraybackslash}p{0.135\linewidth}>{\centering\arraybackslash}p{0.135\linewidth}>{\centering\arraybackslash}p{0.135\linewidth}>{\centering\arraybackslash}p{0.135\linewidth}@{}}
\toprule
\textbf{Config.} & \textbf{FF++ group} & \textbf{Celeb-DF} & \textbf{DFDC} & \textbf{HiDF}
& \textbf{Macro AUC} \\
\midrule
S & 0.493 & 0.675 & 0.885 & 0.889 & 0.735 \\
F & 0.500 & 0.480 & 0.660 & 0.907 & 0.637 \\
C & 0.782 & 0.828 & \textbf{0.978} & 0.981 & 0.893 \\
SF & 0.537 & 0.572 & 0.810 & 0.938 & 0.714 \\
SC & 0.685 & 0.802 & 0.962 & 0.974 & 0.856 \\
FC & \textbf{0.801} & \textbf{0.852} & 0.973 & \textbf{0.986} & \textbf{0.903} \\
SFC (full MDFF) & 0.744 & 0.849 & 0.960 & 0.984 & 0.884 \\
\bottomrule
\end{tabular}
\par\vspace{1mm}
{\tablefootnotefont\raggedright The pooled test split contains 38,383 frames. S, F, and C indicate supplied
spatial, frequency, and CLIP inputs. Bold values mark each column maximum.
All branches and fusion weights remain present. C suppresses the spatial and
frequency inputs; it is distinct from the CLIP-only head in
Table~\ref{tab:baselines}. Effective domain-dropout exposure varies with the
supplied inputs; C always retains its supplied CLIP descriptor. Macro AUC is computed
before rounding the per-group AUCs.
Validation-F1-selected epochs are S: 6, F: 42, C: 22, SF: 2, SC: 11, FC: 18
and SFC: 7, within the 50-epoch training limit. These are selected checkpoints,
not stopping epochs.
\par}
\end{table}

\FloatBarrier
\subsection{Component choices}

Table~\ref{tab:component_ablation} gives the component variants, their test
and validation differences, and selected epochs. The interventions follow
Section~\ref{subsec:diagnostic_protocol}; each variant was trained once.

The temperature comparison has an additional interpretive limit. Across the full-model
runs, the learned temperature ends above its initial value of 2.0, ranging from
2.34 to 2.40 under uniform sampling and from 2.25 to 2.84 with WRS. Its value must be
interpreted jointly with the attention logits. Rescaling the final logit layer
and $\tau$ by the same positive factor leaves the softmax weights unchanged
when the temperature clamp is inactive. The learned value and fixed-temperature
comparison therefore do not isolate an independent temperature effect.

\begin{table}[!htbp]
\mdfftablesetup
\caption{Component diagnostics on test and validation splits (seed 42, uniform sampling)}
\label{tab:component_ablation}
\centering
\setlength{\tabcolsep}{3pt}
\begin{tabular}{@{}>{\raggedright\arraybackslash}p{0.51\linewidth}>{\centering\arraybackslash}p{0.14\linewidth}>{\centering\arraybackslash}p{0.14\linewidth}>{\centering\arraybackslash}p{0.15\linewidth}@{}}
\toprule
\textbf{Variant} & \textbf{Test macro AUC} & \textbf{Test $\Delta$} & \textbf{Validation $\Delta$} \\
\midrule
Full MDFF (SFC) & 0.884 & -- & -- \\
\midrule
w/o label smoothing & 0.875 & $-0.009$ & $-0.013$ \\
Weighted BCE ($\gamma=0$, $\epsilon=0$) & 0.866 & $-0.018$ & $+0.003$ \\
\midrule
w/o Mixup & 0.873 & $-0.011$ & $-0.007$ \\
w/o domain dropout & 0.865 & $-0.019$ & $+0.008$ \\
\midrule
w/o SE/band attention & 0.897 & $+0.012$ & $+0.015$ \\
fixed attention temperature $\tau=1$ & 0.894 & $+0.010$ & $+0.006$ \\
w/o CLIP residual block (identity) & 0.865 & $-0.020$ & $-0.00005$ \\
\bottomrule
\end{tabular}
\par\vspace{1mm}
{\tablefootnotefont\raggedright Here $\Delta$ is variant minus full-MDFF macro AUC on the corresponding
split. The full-model validation macro AUC is $0.8523$. Macro AUC averages the four dataset-group AUCs.
AUCs and differences are rounded independently from the unrounded metrics.
The two displayed AUCs of $0.865$ therefore have different rounded differences
from the full model. The near-zero CLIP-refinement validation difference is
shown to five decimal places to retain its sign. Four test differences fall
within the full model's three-seed range of $0.013$ ($0.8742$--$0.8876$), a
descriptive scale rather than a significance threshold. Validation selected
checkpoints; the variants have no repeated-seed estimates.
Selected epochs, in row order, are 7, 4, 7, 4, 7, 19, 7 and 19. These give
checkpoint locations rather than training durations.
\par}
\end{table}

\section{Comparison with published detector designs}
\label{app:related_work}

Table~\ref{tab:related_work} records the feature sources, trainable components
and evaluation contexts of the designs discussed in Section~\ref{sec:related_work}.
It provides design context rather than a ranking of published scores against MDFF.

\begin{table}[!htbp]
\mdfftablesetup
\caption{Representative detectors, their feature and training choices, and evaluation contexts}
\label{tab:related_work}
\centering
\setlength{\tabcolsep}{3.5pt}
\begin{tabular}{@{}>{\raggedright\arraybackslash}p{0.19\linewidth}>{\raggedright\arraybackslash}p{0.46\linewidth}>{\raggedright\arraybackslash}p{0.30\linewidth}@{}}
\toprule
\textbf{Method} & \textbf{Features and training} & \textbf{Evaluation context} \\
\midrule
Task-trained Xception~\citep{rossler2019faceforensics}
  & CNN trained on manipulation labels & FF++ face forgeries \\
Face X-ray~\citep{li2020facexray}
  & Learned blending-boundary representation & Face-forgery transfer \\
SBI~\citep{shiohara2022sbi}
  & Detector trained on self-blended images & Face-forgery transfer \\
F3-Net~\citep{qian2020f3net}
  & DCT components and local frequency statistics; trained two-stream model & Face forgeries \\
\citet{luo2021highfrequency}
  & RGB and multi-scale high-frequency features with cross-modality attention & Face-forgery transfer \\
SPSL~\citep{liu2021spsl}
  & Spatial images and phase in a trained shallow Xception & Face-forgery transfer \\
UniFD~\citep{ojha2023universal}
  & Frozen CLIP; linear classifier or nearest neighbour & General synthetic images \\
RINE~\citep{koutlis2024rine}
  & Intermediate CLIP representations with learned aggregation & General synthetic images \\
Wavelet-CLIP~\citep{baru2024waveletclip}
  & Frozen CLIP features with a trained wavelet-based head & Face forgeries \\
FatFormer~\citep{liu2023fatformer}
  & Image/frequency adapters and language-guided learning & General synthetic images \\
Forensics Adapter~\citep{cui2025forensicsadapter}
  & Frozen CLIP; learned boundary adapter and token interactions & Local facial forgeries \\
Effort~\citep{yan2025effort}
  & Frozen principal and trainable complementary encoder subspaces & General AI-generated images, including faces \\
GenD~\citep{yermakov2025gend}
  & Layer-normalisation tuning; paired training data & Cross-benchmark detection \\
ForgeLens~\citep{chen2024clip}
  & Guidance and integration of frozen CLIP stages & UniversalFakeDetect and GenImage (separate training protocols) \\
\midrule
\textbf{MDFF (ours)}
  & Cached Xception, radial FFT power, and CLIP; trained fusion head & Pooled and LOO testing on four dataset groups \\
\bottomrule
\end{tabular}
\end{table}

\section{Gate weights, calibration and fitting}
\label{app:additional_diagnostics}
\label{subsec:additional_diagnostics}

\subsection{Attention weights}

\begin{figure}[!htbp]
    \centering
    \includegraphics[width=\textwidth]{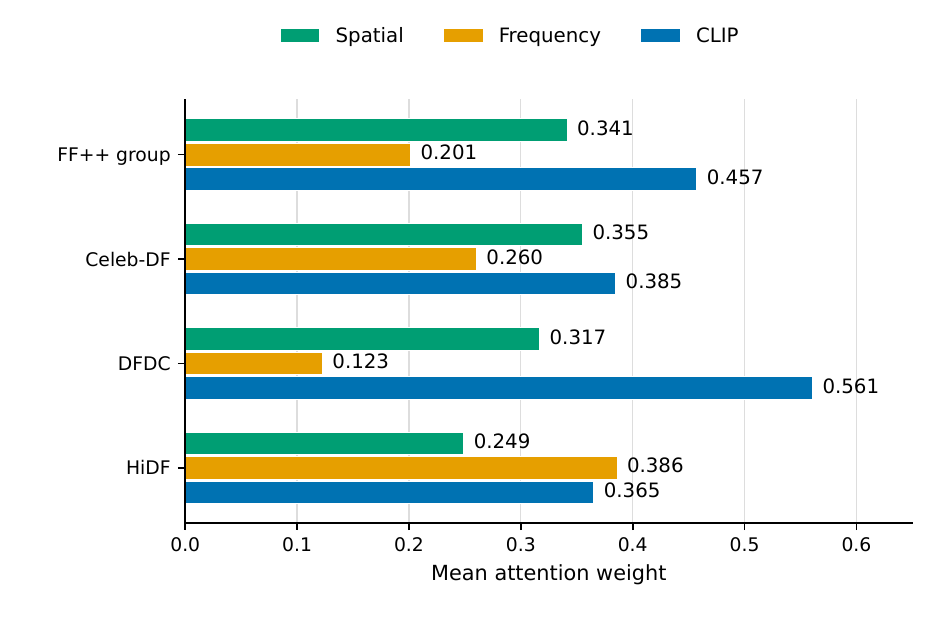}
    \caption{Mean spatial, frequency, and CLIP gate weights over test frames in
    each dataset group for MDFF under uniform sampling (seed 42). Values describe average
    gate allocation, not causal feature importance}
    \label{fig:domain_weights}
\end{figure}

Fig.~\ref{fig:domain_weights} shows mean attention weights for the seed-42 model under uniform sampling. CLIP weights range from 0.365 on HiDF to 0.561 on DFDC. On HiDF,
the frequency weight (0.386) exceeds the CLIP weight (0.365). These averages
describe gate allocation across each dataset group. They do not show how the
weights vary between individual frames or establish an input's causal importance.

\FloatBarrier
\subsection{Calibration and training behaviour}

\begin{figure}[!htbp]
    \centering
    \includegraphics[width=\textwidth]{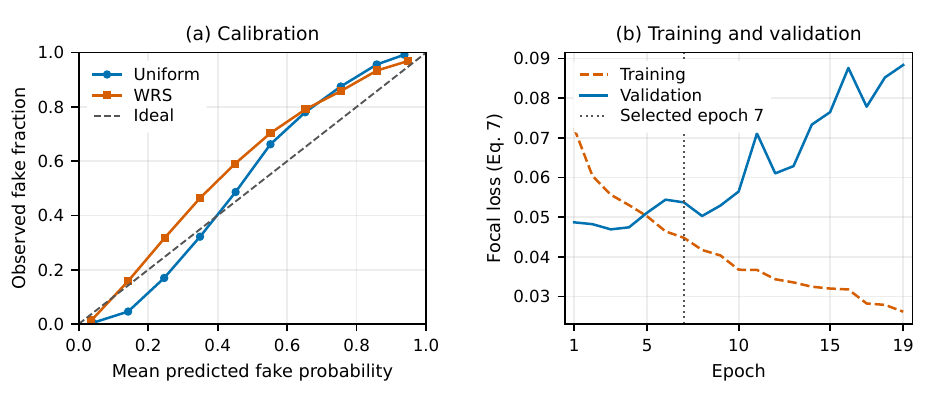}
    \caption{Calibration and fitting behaviour on the pooled split (seed 42).
    (a) Approximate reliability curves for uniform sampling and WRS; the dashed
    diagonal denotes ideal calibration. (b) Approximate training and validation
    focal loss (Eq.~\eqref{eq:focal}) for uniform sampling. The dotted line marks
    the validation-F1-selected checkpoint at epoch 7}
    \label{fig:calibration_loss}
    \label{fig:calibration}
    \label{fig:loss}
\end{figure}

Fig.~\ref{fig:calibration_loss}(a) reports reliability diagrams for the seed-42 models under uniform sampling
and with WRS. The curve under uniform sampling crosses the
ideal calibration line: it overestimates fake probability in the lowest bins
and underestimates it in the higher bins, consistent with scores compressed
toward $0.5$. The WRS curve lies above the diagonal in nine of ten bins,
indicating underestimation of fake probability across most bins. From the
reconstructed curves, the maximum bin-level gap is approximately $0.128$ under
uniform sampling and $0.152$ with WRS, with the largest
gaps under uniform sampling in bins whose mean predicted probabilities are approximately
$0.55$--$0.75$; with WRS, they are approximately $0.45$--$0.65$. These lie around
and above the decision threshold. Per-bin sample counts and per-sample
prediction scores are unavailable, so population-weighted expected calibration
error (ECE) and Brier score are not
reported.

The training objective provides possible explanations for these curves. Label
smoothing sets the hard-label targets to $0.025$ and $0.975$, and feature-level
Mixup interpolates both inputs and labels. Focal modulation down-weights
well-predicted examples. Prior studies show that label smoothing,
Mixup, and focal loss can change confidence and
calibration~\citep{muller2019smoothing,thulasidasan2019calibration,mukhoti2020calibration}.
Class weighting and WRS also change the training objective or sampling
distribution. The retained curves cannot distinguish their contributions.
The attention-softmax temperature $\tau$ acts inside the fusion gate and is
separate from any output-probability calibration temperature.

The loss curves in Fig.~\ref{fig:calibration_loss}(b) use one-based epochs. Both curves report the focal
objective in Eq.~\eqref{eq:focal}; training applies feature Mixup and domain
dropout, while validation disables them and network dropout. Their levels are
affected by the different input and regularisation conditions.
In the reconstructed curves, validation loss reaches its minimum
at epoch 3 and subsequently rises overall while training loss continues to fall,
a pattern consistent with overfitting. The validation-F1 rule selects epoch 7
for seed 42, illustrating that its optimum differs from the loss minimum.
Across seeds 42, 123, and 456, MDFF checkpoints are selected at epochs 7, 6,
and 7; the CLIP checkpoints at 23, 19, and 20; and the frequency-only checkpoints
at 23, 33, and 24. These are selected epochs, not a controlled
comparison of learning speed. The controls needed to attribute these differences to a head or descriptor
are discussed in Section~\ref{subsec:validity_limits}.

\FloatBarrier
\setlength{\bibsep}{0.5\baselineskip}
\bibliography{references}

\end{document}